\PassOptionsToPackage{hyphens}{url}
\documentclass[a4paper,fleqn]{cas-dc}

\usepackage[american]{babel}
\usepackage[numbers,sort&compress]{natbib}
\usepackage{xurl}
\usepackage{subcaption}
\usepackage{subfiles}
\usepackage{float}
\usepackage{algorithm}
\usepackage{algorithmic}
\usepackage{tabularx}
\usepackage{listings}
\usepackage{microtype}
\usepackage{placeins}
\usepackage{needspace}

\makeatletter
\let\sageOriginalDbflt\@dbflt
\def\@dbflt#1{\@ifnextchar[{\@xdblfloat{#1}}{\edef\reserved@a{\noexpand\@xdblfloat{#1}[\csname fps@#1\endcsname]}\reserved@a}}
\makeatother
\renewcommand{\dbltopfraction}{.60}
\begin{document}
\stmclbsetup{before=0pt}
\stmausetup{before=6pt}
\shorttitle{SAGE: Efficient Visual Reinforcement Learning}
\shortauthors{X. Jing et al.}
\title[mode=title]{State-Assisted Guidance for Efficient Visual Reinforcement Learning}
\nonumnote{Code, experimental data, and trained model weights for 13 tasks across
the three benchmarks are available at
\url{https://github.com/Jamekais/SAGE}.}
\author[1]{Xiaosong Jing}
\ead{3220251300@bit.edu.cn}
\author[2]{Zeyu Wang}
\author[1]{Yan Zhang}
\author[1]{Jiamu Liu}
\author[3]{Mingzhong Wang}
\author[1]{Xin Li}
\cormark[1]
\ead{xinli@bit.edu.cn}
\cortext[cor1]{Corresponding author.}
\affiliation[1]{organization={Beijing Institute of Technology},
    addressline={5 Zhongguancun South Street, Haidian District},
    city={Beijing}, postcode={100081}, country={China}}
\affiliation[2]{organization={Renmin University of China},
    addressline={59 Zhongguancun Street, Haidian District},
    city={Beijing}, postcode={100872}, country={China}}
\affiliation[3]{organization={School of Science, Technology and Engineering, University of the Sunshine Coast},
    country={Australia}}

\begin{abstract}
Visual reinforcement learning often suffers from poor sample efficiency because extracting control-relevant features from high-dimensional images is difficult. Simulator-provided physical state vectors can support training even when the deployed policy must act from images alone. We propose State-Assisted Guidance for Efficient visual reinforcement learning (SAGE), which uses these vectors to improve visual representation and policy learning. Asymmetric contrastive learning aligns visual features with state features, while auxiliary dynamics and reward prediction regularize both encoders. A jointly trained state-based teacher provides action targets for policy distillation and value targets for a separate visual critic. SAGE progressively increases the visual student's share of environment interaction, reducing the distribution mismatch between teacher-assisted data collection and vision-only deployment. Experiments on the DeepMind Control Suite, Meta-World, and Adroit show improved sample efficiency and final performance over the evaluated visual reinforcement learning baselines. Comparisons with state-assisted methods and component ablations support the coordinated use of representation, action, and value guidance with progressive policy handover. Only the image encoder and visual actor are required at evaluation time.
\end{abstract}


\maketitle
\hypersetup{pdfauthor={Xiaosong Jing, Zeyu Wang, Yan Zhang, Jiamu Liu, Mingzhong Wang, Xin Li}}

\section{Introduction}
Learning continuous control policies from high-dimensional image observations remains a fundamental challenge in reinforcement learning, largely because the agent must identify task-relevant physical factors from complex and potentially distracting visual inputs. Data augmentation~\citep{laskin2020reinforcement,yarats2020image} and predictive representation learning~\citep{schwarzer2021data} have improved sample efficiency in learning from pixels. Prior work has also improved visual representation learning through auxiliary objectives such as reconstruction~\citep{yarats2021improving}, temporal prediction~\citep{gelada2019deepmdp}, multi-view learning~\citep{dunion2024multiview,wang2025learning}, and contrastive learning~\citep{laskin2020curl,NEURIPS2023_96d00450}. However, preserving control-relevant structure while remaining insensitive to task-irrelevant visual variation remains an important representation-learning challenge~\citep{zhang2021learning,hansen2021stabilizing}. Policies learned from pixels often underperform those trained on compact physical state vectors, such as joint positions and velocities or object poses. This gap is particularly pronounced in embodied control, where complex kinematics, high-dimensional action spaces, and visual distractors make relevant physical information difficult to infer. We study \emph{state-assisted visual reinforcement learning}: physical state vectors are available during simulation-based training, but the final policy must act from images alone. The central question is how to use this structured training signal to improve visual learning while preserving vision-only deployment.

Prior work uses training-time state information through asymmetric critics~\citep{pinto2018asymmetric} and teacher--student transfer~\citep{rusu2015policy,messikommer2025student}. Asymmetric Actor Critic (AAC) conditions value estimation on physical states and optionally adds a state-prediction bottleneck, while Student-Informed Teacher Training aligns features and encourages teacher behavior that the student can imitate. Model-based approaches also exploit training-only privileged information: Scaffolder~\citep{hu2024privileged} uses privileged sensing to support world modeling and exploration, while PIGDreamer~\citep{huang2025pigdreamer} combines privileged representation alignment with asymmetric critics for safe policy learning. These advances motivate three coupled design questions for state-assisted visual learning: how to extract control-relevant visual features, how to transfer stable action and value targets, and how to expose the student to trajectories induced by its own actions.

To address these questions, we introduce SAGE, a state-assisted visual reinforcement learning framework that jointly trains a state-based teacher and visual student. The teacher uses simulator-provided physical state vectors; the student uses images. Asymmetric contrastive learning aligns visual features with state representations to preserve task-relevant information and suppress nuisance variation. Auxiliary dynamics and reward prediction regularize both branches toward information relevant to control, while actor and critic updates use replayed environment transitions. The teacher supplies action targets to the visual actor and value targets to the visual critic. Progressive policy handover increases the visual student's share of data collection, supporting early exploration and reducing the distribution mismatch between training and vision-only deployment.

Our contributions are summarized as follows:
\begin{itemize}
    \item We develop a state-assisted framework that coordinates representation alignment, auxiliary prediction, and separate action and value transfer to train a vision-only policy.
    \item We introduce progressive behavior handover, coupling concurrent teacher--student learning with an increasing share of student-generated experience to reduce the mismatch between teacher-assisted training and visual deployment.
    \item Experiments across DMControl, Meta-World, and Adroit demonstrate gains in sample efficiency and final performance; additional tests show robustness to dynamic background distractions.
\end{itemize}

\section{Related Work}
\subsection{Visual representation learning}
Visual reinforcement learning uses data augmentation to reduce sensitivity to appearance changes, as in RAD, DrQ, DrQ-v2, and SVEA~\citep{laskin2020reinforcement,yarats2020image,yarats2022mastering,hansen2021stabilizing}. Auxiliary objectives further shape what the visual encoder retains. CURL~\citep{laskin2020curl} contrasts augmented views of the same image. SPR~\citep{schwarzer2021data} predicts future latents from a learned transition model, and TACO~\citep{NEURIPS2023_96d00450} uses a contrastive objective to relate the current observation and intervening actions to the future observation. DeepMDP~\citep{gelada2019deepmdp} uses reward and transition prediction to learn control-relevant features, while DBC~\citep{zhang2021learning} uses a bisimulation metric to bring states with similar rewards and dynamics closer in latent space. SAGE uses asymmetric contrastive learning to align image features with representations of paired simulator states.

\subsection{Privileged critics and policy transfer}
Asymmetric Actor Critic (AAC)~\citep{pinto2018asymmetric} optimizes an image-based actor through a state-conditioned critic, with an optional state-prediction bottleneck. Policy distillation~\citep{rusu2015policy} transfers behavior by supervising the student's action distribution. Rapid Motor Adaptation (RMA)~\citep{kumar2021rma} trains a base controller with privileged environment factors, then regresses their latent encoding from recent robot states and actions for use by the same controller. Student-Informed Teacher Training (SITT)~\citep{messikommer2025student} aligns teacher and student features with a shared action decoder and penalizes disagreement with a proxy student during teacher training. SAGE distills the state teacher's action means into the visual actor and its Q-values into a separate visual critic that also learns from temporal-difference targets.

\subsection{World models with privileged information}
Learned dynamics can support policy optimization in imagination or model-predictive planning, as in DreamerV3~\citep{hafner2025mastering} and TD-MPC2~\citep{hansen2024tdmpc}. Informed Dreamer~\citep{lambrechts2024informed} learns a world model by predicting training-only observations. Scaffolder~\citep{hu2024privileged} uses privileged sensing to train a world model and an exploration policy. Its privileged reward and value estimates guide updates to the target policy on imagined trajectories. PIGDreamer~\citep{huang2025pigdreamer} aligns observation-based and privileged-informed latent distributions and uses privileged reward and cost critics to optimize the policy in imagination. In SAGE, dynamics and reward prediction serve as auxiliary representation objectives, and actor and critic updates use replayed environment transitions.

\subsection{Experience collection and distribution shift}
DAgger~\citep{ross2011reduction} labels learner-visited states with expert actions and allows the expert's share of control to decay. Learning by Cheating~\citep{chen2020learning} uses interactive imitation to transfer a privileged driving policy to a visual student. \citet{schwab2019simultaneously} use feature-based auxiliary policies to collect experience for visual control. Attention-Privileged Reinforcement Learning (APRiL)~\citep{salter2021attention} aligns attention using object segmentations and collects equally from state and image policies. Concurrent Teacher--Student reinforcement learning (CTS)~\citep{wang2024cts} trains a shared actor and critic from parallel teacher and student groups. Table~\ref{tab:related_mechanisms} distinguishes mixed collection from scheduled handover. SAGE progressively increases the probability of visual control at each step while both policies learn from shared replay.

\begin{table*}[pos=t]
    \centering
    \small
    \caption{Comparison of training mechanisms in related methods and SAGE.}
    \label{tab:related_mechanisms}
    \renewcommand{\arraystretch}{1.12}
    \begin{tabularx}{\linewidth}{@{}l*{7}{>{\centering\arraybackslash}X}@{}}
        \toprule
        & & \multicolumn{2}{c}{Policy transfer}
          & \multicolumn{2}{c}{Value guidance}
          & \multicolumn{2}{c@{}}{Experience collection} \\
        \cmidrule(lr){3-4}\cmidrule(lr){5-6}\cmidrule(l){7-8}
        Method & \shortstack{Feature or\\attention\\alignment} & \shortstack{Action\\imitation}
          & \shortstack{Shared\\controller} & \shortstack{Privileged\\critic}
          & \shortstack{Value\\distillation} & \shortstack{Mixed\\collection}
          & \shortstack{Increasing\\learner share} \\
        \midrule
        AAC~\citep{pinto2018asymmetric}   & $\times$     & $\times$     & $\times$     & $\checkmark$ & $\times$     & $\times$         & $\times$ \\
        RMA~\citep{kumar2021rma}         & $\checkmark$ & $\times$     & $\checkmark$ & $\times$     & $\times$     & $\times$         & $\times$ \\
        SITT~\citep{messikommer2025student} & $\checkmark$ & $\times$   & $\checkmark$ & $\times$     & $\times$     & $\times$         & $\times$ \\
        Scaffolder~\citep{hu2024privileged} & $\times$   & $\times$     & $\times$     & $\checkmark$ & $\times$     & $\checkmark$     & $\times$ \\
        PIGDreamer~\citep{huang2025pigdreamer} & $\checkmark$ & $\times$ & $\times$   & $\checkmark$ & $\times$     & $\times$         & $\times$ \\
        DAgger~\citep{ross2011reduction}  & $\times$     & $\checkmark$ & $\times$     & $\times$     & $\times$     & $\checkmark^{*}$ & $\checkmark^{*}$ \\
        APRiL~\citep{salter2021attention} & $\checkmark$ & $\times$   & $\times$     & $\checkmark$ & $\times$     & $\checkmark$     & $\times$ \\
        CTS~\citep{wang2024cts}          & $\checkmark$ & $\times$     & $\checkmark$ & $\checkmark$ & $\times$     & $\checkmark$     & $\times$ \\
        \midrule
        \textbf{SAGE}                   & $\checkmark$ & $\checkmark$ & $\times$     & $\times$     & $\checkmark$ & $\checkmark$     & $\checkmark$ \\
        \bottomrule
    \end{tabularx}
    \par\smallskip
    \begin{minipage}{\linewidth}\footnotesize\raggedright
    \textit{Note.} $\checkmark$ and $\times$ indicate presence and absence in the original method. Alignment uses a loss on paired learned features or attention maps. Action imitation supervises the learner with expert actions or action distributions. Controller sharing includes reusing a base policy or sharing an action decoder. A privileged critic contributes to updates of an actor operating on deployment observations. Value distillation transfers value targets to a separate critic. Mixed collection uses both policies within the same training phase, and increasing learner share requires an explicit schedule. $^{*}$DAgger's decaying mixture is optional.
    \end{minipage}
\end{table*}

\section{Preliminaries}
\subsection{Visual Reinforcement Learning}
We formulate visual reinforcement learning as a partially observed Markov decision process (POMDP) \(\mathcal{M} = \langle\mathcal{X},\mathcal{O},\mathcal{A},P,p_o,r,\gamma \rangle\), where \(\mathcal{X}\) denotes the underlying state space, \(\mathcal{O}\) the image observation space, \(\mathcal{A}\) the action space, \(P\) the transition dynamics, \(p_o\) the image observation model, \(r\) the reward function, and \(\gamma\in[0,1)\) the discount factor. At environment timestep \(t\), the agent receives \(o_t\sim p_o(\cdot\mid x_t)\), selects \(a_t\), obtains \(r_t=r(x_t,a_t)\), and the environment transitions according to $x_{t+1}\sim P(\cdot\mid x_t,a_t)$, where \(x_t\in\mathcal{X}\) is the underlying state and \(o_t\in\mathcal{O}\) is the corresponding image observation. During training, the simulator additionally exposes a physical state vector \(s_t=h_s(x_t)\in\mathcal{S}\subseteq\mathbb{R}^{d_s}\), containing numerical quantities such as joint positions and velocities or object poses. We use \emph{state vector} for this compact observation, distinguishing it from the underlying environment state \(x_t\).

A vision-only policy acts solely from image observations, typically through an encoder \(E_o\) that maps \(o_t\) to a latent representation \(z_t^o=E_o(o_t)\), from which actions are sampled as \(a_t\sim\pi_o(\cdot\mid z_t^o)\). The objective is to maximize the expected discounted return \(J(\pi_o)=\mathbb{E}_{\pi_o}\left[\sum_{t=0}^{\infty}\gamma^t r_t\right]\). Compared with state-based reinforcement learning, visual reinforcement learning is more challenging because the agent must learn both task-relevant representations and control policies from high-dimensional and potentially distracting observations.

\subsection{State-Assisted Visual Reinforcement Learning}
We consider a state-assisted visual reinforcement learning setting in which paired transition tuples \((s_t,o_t,a_t,r_t,s_{t+1},o_{t+1})\) are available during training. The additional input \(s_t\) is a numerical physical state vector that provides structured information about the system for visual representation and policy learning.

The state vector is available only during training; the final policy must act exclusively from image observations:
\begin{equation}
\pi_{\mathrm{deploy}}(a_t\mid o_t)=\pi_o\bigl(a_t\mid E_o(o_t)\bigr).
\end{equation}
Thus, physical state information serves as training supervision, while the policy's evaluation and deployment inputs remain images.

\section{Method}
\label{sec:method}

\begin{figure*}[pos=t]
    \centering
    \includegraphics[width=\textwidth]{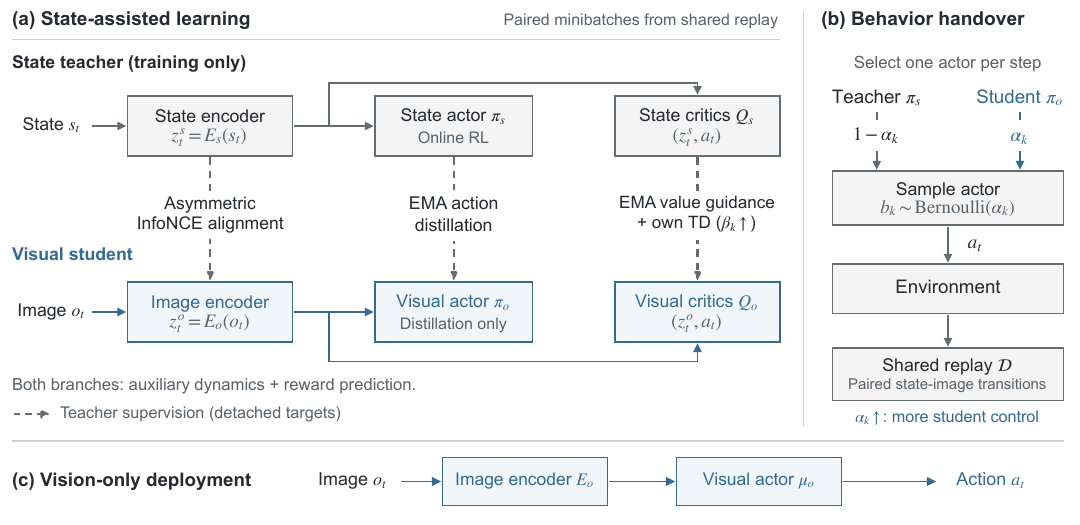}
    \caption{Overview of SAGE. (a) The state teacher guides the visual student through asymmetric contrastive alignment, action distillation from its EMA actor, and value guidance from its EMA critics. Both branches use auxiliary dynamics and reward prediction. The visual critic also uses temporal-difference (TD) learning with weight $\beta_k$. (b) The selector samples the student with probability $\alpha_k$ and the online teacher otherwise, storing paired transitions in shared replay. (c) Deployment uses the image encoder and visual actor. Solid arrows show forward or data flow. Dashed arrows show detached supervision.}
    \label{fig:overview}
    \label{fig:sage_framework}
\end{figure*}

\subsection{Framework Overview: Three Levels of State Guidance}
\label{sec:method_overview}
SAGE uses training-time state information to guide representation learning, actor--critic learning, and data collection. Coordinating these levels provides teacher supervision on trajectories increasingly generated by the visual student.

As shown in Fig.~\ref{fig:overview}(a), SAGE maintains a state-based teacher and a visual student. Both branches learn concurrently from a shared replay buffer $\mathcal D$ containing paired transitions $(s_t,o_t,a_t,r_t,s_{t+1},o_{t+1},d_t)$, where $d_t$ indicates termination. Their encoders produce
\begin{equation}
    z_t^s = E_s(s_t), \qquad z_t^o = E_o(o_t),
    \label{obs_and_state_encoder}
\end{equation}
where $E_s$ and $E_o$ denote the state and image encoders. Unless specified otherwise, expectations below are over replayed transitions and the indicated policy samples; $t$ indexes environment transitions and $k$ indexes training progress.

\textbf{Representation guidance} aligns visual latents with paired state latents, while dynamics and reward prediction anchor both representations to the control task (Section~\ref{sec:representation}). \textbf{Action and value guidance} transfers the teacher's action means and Q-values through separate supervision paths to the visual actor and critic (Section~\ref{sec:actor_critic}). \textbf{Behavior handover} increases the student's probability of controlling the environment, so that shared replay increasingly includes the consequences of its own decisions (Section~\ref{sec:handover}; Fig.~\ref{fig:overview}(b)). Deployment retains only $E_o$ and the visual actor (Fig.~\ref{fig:overview}(c)).

\subsection{Asymmetric State--Vision Representation Learning}
\label{sec:representation}
The representation pathway in Fig.~\ref{fig:overview}(a) combines cross-modal correspondence with within-branch prediction. Contrastive alignment supplies a physical reference for visual learning; auxiliary prediction requires the latents to retain information relevant to transitions and rewards.

\subsubsection{State-Anchored Contrastive Alignment}
For a minibatch $\{(o^{(i)},s^{(i)})\}_{i=1}^{N}$, each visual latent $z_o^{(i)}$ is a query whose positive key is the synchronized state latent $z_s^{(i)}$; the other state latents serve as negative keys. We define a bilinear compatibility score and the corresponding matching probability as
\begin{equation}
\begin{aligned}
g_{ij} &= (z_o^{(i)})^\top W\,\mathrm{sg}(z_s^{(j)})/\tau,\\
p_{ij} &= \frac{\exp(g_{ij})}{\sum_{\ell=1}^{N}\exp(g_{i\ell})},
\end{aligned}
\label{eq:contrastive_matching}
\end{equation}
where $W$ is a learnable bilinear projection, $\tau>0$ is the temperature, and $\mathrm{sg}(\cdot)$ denotes stop-gradient throughout this paper. The asymmetric InfoNCE objective is
\begin{equation}
\label{eq:nce_loss}
\mathcal{L}_{\mathrm{NCE}}
=
-\frac{1}{N}\sum_{i=1}^{N}
\log p_{ii}.
\end{equation}

This loss learns which state latent corresponds to an image, without requiring coordinatewise equality of the two representations. Its asymmetry specifies the direction of transfer: $\mathcal L_{\mathrm{NCE}}$ updates $E_o$ and $W$, while the state keys remain fixed within that update. The state encoder is still learned through its own critic and auxiliary objectives, so it supplies an evolving control-oriented reference rather than a frozen embedding.

For latent random variables $Z_o=E_o(O)$ and $Z_s=E_s(S)$, the standard InfoNCE result~\citep{oord2018representation} gives $I(Z_o;Z_s)\geq\log N-\mathbb E[\mathcal L_{\mathrm{NCE}}]$, where positive pairs are drawn from the joint distribution and negative state latents are sampled independently from their marginal. At fixed $N$, minimizing the expected loss therefore maximizes this mutual-information lower bound. Stop-gradient changes only the backward updates, leaving this standard interpretation of the forward objective unchanged. Empirical alignment measurements are provided in Appendix~\ref{app:Mutual}.

\subsubsection{Dynamics and Reward Anchoring}
For each branch $b\in\{s,o\}$, the model $T_b$ predicts a diagonal Gaussian over the next latent and $R_b$ predicts the immediate reward, both conditioned on $(z_t^b,a_t)$:
\begin{equation}
\begin{aligned}
\mathcal{L}_{\text{dyn}}^b
&=
\mathbb{E}\left[
-\log T_b\!\left(\mathrm{sg}(z_{t+1}^b)\mid z_t^b,a_t\right)
\right], 
\\
\mathcal{L}_{\text{rew}}^b
&=
\mathbb{E}\left[
\left\|R_b(z_t^b, a_t) - r_t\right\|_2^2
\right].
\end{aligned}
\label{eq:auxiliary_prediction}
\end{equation}
The prediction loss detaches the next-latent target. These auxiliary objectives shape the state reference for alignment and complement paired state supervision in the visual branch. The combined representation objective is
\begin{equation}
\mathcal{L}_{\text{repr}}
=
\mathcal{L}_{\text{NCE}}
+
\sum_{b \in \{o,s\}}
\left(
\mathcal{L}_{\text{dyn}}^b
+
\mathcal{L}_{\text{rew}}^b
\right).
\label{repr_loss}
\end{equation}
These predictors provide auxiliary training signals; policy learning uses replayed environment transitions rather than imagined rollouts or planning through $T_b$.

\subsection{State-Guided Action and Value Transfer}
\label{sec:actor_critic}
The middle and right supervision paths in Fig.~\ref{fig:overview}(a) transfer control information beyond latent correspondence. Each branch $b\in\{s,o\}$ has an actor $\pi_b$, twin critics $Q_{b,1},Q_{b,2}$, and target critics $Q_{b,1}^{-},Q_{b,2}^{-}$. Target critics are exponential moving averages (EMA) of their online counterparts. The state branch learns through reinforcement learning and supplies targets to two distinct student objectives: action matching for the visual actor and scheduled value guidance for the visual critic.

Each actor is an MLP predicting an action mean. We write the underlying, unclipped Gaussian policies with the same prescribed isotropic covariance $\sigma_k^2 I$, where $\sigma_k$ is linearly annealed to a positive minimum:
\begin{equation}
\pi_i(a\mid z^i)
=
\mathcal N\left(\mu_i(z^i),\sigma_k^2 I\right),
\qquad i\in\{s,o\}.
\end{equation}
Before clipping, action samples are obtained through reparameterization:
\begin{equation}
\tilde a^i(z^i,\epsilon)
=
\mu_i(z^i)+\sigma_k\epsilon,
\qquad
\epsilon\sim\mathcal N(0,I).
\end{equation}
Training uses bounded, noise-clipped exploration (Appendix~\ref{Code_details}).
\subsubsection{An Online State-Based Teacher}
The teacher is trained concurrently with the student on shared replay. For clarity, TD targets below use one-step notation; experiments use three-step returns (Appendix~\ref{Code_details}). The teacher's critic target is
\begin{equation}
y_t^s
=
r_t
+
\gamma(1-d_t)
\min_{i\in\{1,2\}}
Q_{s,i}^{-}
\left(
z_{t+1}^s,
\tilde a_{t+1}^s
\right),
\end{equation}
where $\tilde a_{t+1}^s\sim\pi_s(\cdot\mid z_{t+1}^s)$ and the entire bootstrap target is detached. The state critics minimize
\begin{equation}
\mathcal{L}_{Q_s}
=
\mathbb{E}
\left[
\sum_{i=1}^{2}
\left(
Q_{s,i}(z_t^s,a_t)-y_t^s
\right)^2
\right].
\label{Loss_Qs}
\end{equation}
The state actor is updated to maximize the predicted action value conditioned on the state representation:
\begin{equation}
\mathcal L_{\pi_s}
=
-
\mathbb E_{
z_t^s,\,
\tilde a_t^s\sim\pi_s(\cdot\mid z_t^s)
}
\left[
\min_{i\in\{1,2\}}
Q_{s,i}
\left(
z_t^s,\tilde a_t^s
\right)
\right].
\label{loss_pis}
\end{equation}
The teacher receives compact physical inputs and can learn control behavior without first solving visual feature extraction. Its role is to provide an online source of supervision; it does not require a separately pretrained expert.

\subsubsection{EMA-Teacher Action Distillation}
Directly matching a changing online actor exposes the student to rapidly moving action targets. We maintain an EMA target state actor $\pi_s^{-}$ with mean $\mu_s^{-}$ to smooth this supervision. For the underlying, unclipped Gaussians above, their shared covariance gives the exact relation
\begin{equation}
\begin{aligned}
&D_{\mathrm{KL}}\!\left(\pi_s^{-}(\cdot\mid z_t^s)\,\|\,\pi_o(\cdot\mid z_t^o)\right)\\
&\qquad=\frac{\|\mu_s^{-}(z_t^s)-\mu_o(z_t^o)\|_2^2}{2\sigma_k^2}.
\end{aligned}
\label{eq:policy_kl}
\end{equation}

Thus, at a fixed training step, mean matching has the same minimizers as Gaussian policy matching. SAGE uses the unscaled mean-squared objective
\begin{equation}
\mathcal{L}_{\pi_o}
=
\mathcal{L}_{\mathrm{dist}}^{\pi}
=
\mathbb{E}
\left[
\left\|
\mu_o(z_t^o)
-
\mathrm{sg}\left(\mu_s^{-}(z_t^s)\right)
\right\|_2^2
\right].
\label{Loss_pio}
\end{equation}
The teacher target is detached, and actor updates treat the encoder outputs as constants. Equation~\eqref{Loss_pio} therefore updates only the visual actor. The two student supervision paths serve different roles: the actor learns teacher actions directly, while the visual critic shapes the image representation through value learning. The visual actor is optimized entirely through distillation.

\subsubsection{Scheduled Teacher-to-Student Value Transfer}
Early visual value learning couples an evolving image representation with a bootstrapped target. To provide an additional reference, we evaluate each replayed action using the target state critics,
\begin{equation}
\bar q_t^s=\mathrm{sg}\!\left(\min_{j\in\{1,2\}}Q_{s,j}^{-}(z_t^s,a_t)\right),
\end{equation}
and distill this value into both visual critics:

\begin{equation}
\mathcal{L}_{Q_o}^{\mathrm{guide}}
=
\mathbb{E}\!
\left[
\sum_{i=1}^{2}
\left(
Q_{o,i}(z_t^o,a_t)
-
\bar q_t^s
\right)^2
\right],
\label{eq:qo_guide_loss}
\end{equation}
The minimum follows the clipped double-Q design. Using the same replayed action in the teacher and student estimates transfers action-conditioned values rather than matching values at different policy actions. Alongside this teacher target, the visual branch constructs its own Bellman target,
\begin{equation}
y_t^o
=
r_t
+
\gamma(1-d_t)
\min_{i\in\{1,2\}}
Q_{o,i}^{-}
\left(
z_{t+1}^o,
\tilde a_{t+1}^o
\right),
\end{equation}
where $\tilde a_{t+1}^o\sim\pi_o(\cdot\mid z_{t+1}^o)$ and the target is detached. Its TD loss is
\begin{equation}
\mathcal{L}_{Q_o}^{\mathrm{TD}}
=
\mathbb{E}
\left[
\sum_{i=1}^{2}
\left(
Q_{o,i}(z_t^o,a_t)-y_t^o
\right)^2
\right].
\label{eq:qo_tdloss}
\end{equation}
The visual critic interpolates between these two supervision sources:
\begin{equation}
\mathcal{L}_{Q_o}
=
(1-\beta_k)\mathcal{L}_{Q_o}^{\mathrm{guide}}
+
\beta_k\mathcal{L}_{Q_o}^{\mathrm{TD}},
\label{Loss_Qo}
\end{equation}
where the coefficient \(\beta_k\) is scheduled as
\begin{equation}
\beta_k
=
\beta_{\mathrm{init}}
+
\left(\beta_{\max}-\beta_{\mathrm{init}}\right)
\min\left(\frac{k}{T_\beta}, 1\right),
\end{equation}
with $0\leq\beta_{\mathrm{init}}\leq\beta_{\max}\leq1$ and transition duration $T_\beta$. With both targets detached, Eq.~\eqref{Loss_Qo} has the same online gradients as squared regression toward
\begin{equation}
\widetilde y_{t,k}^o=(1-\beta_k)\bar q_t^s+\beta_k y_t^o.
\label{eq:effective_value_target}
\end{equation}
This equivalence makes the schedule's role explicit: small $\beta_k$ emphasizes teacher values, while larger $\beta_k$ emphasizes the student's own Bellman target. When $\beta_{\max}<1$, teacher guidance remains active at the end of training. The loss updates $E_o$ and the visual critics, transmitting value information into the representation without sending gradients into the state teacher.

\begin{figure}[pos=htbp]
	\centering
	\begin{subfigure}{0.29\columnwidth}
		\centering
		\includegraphics[width=\linewidth]{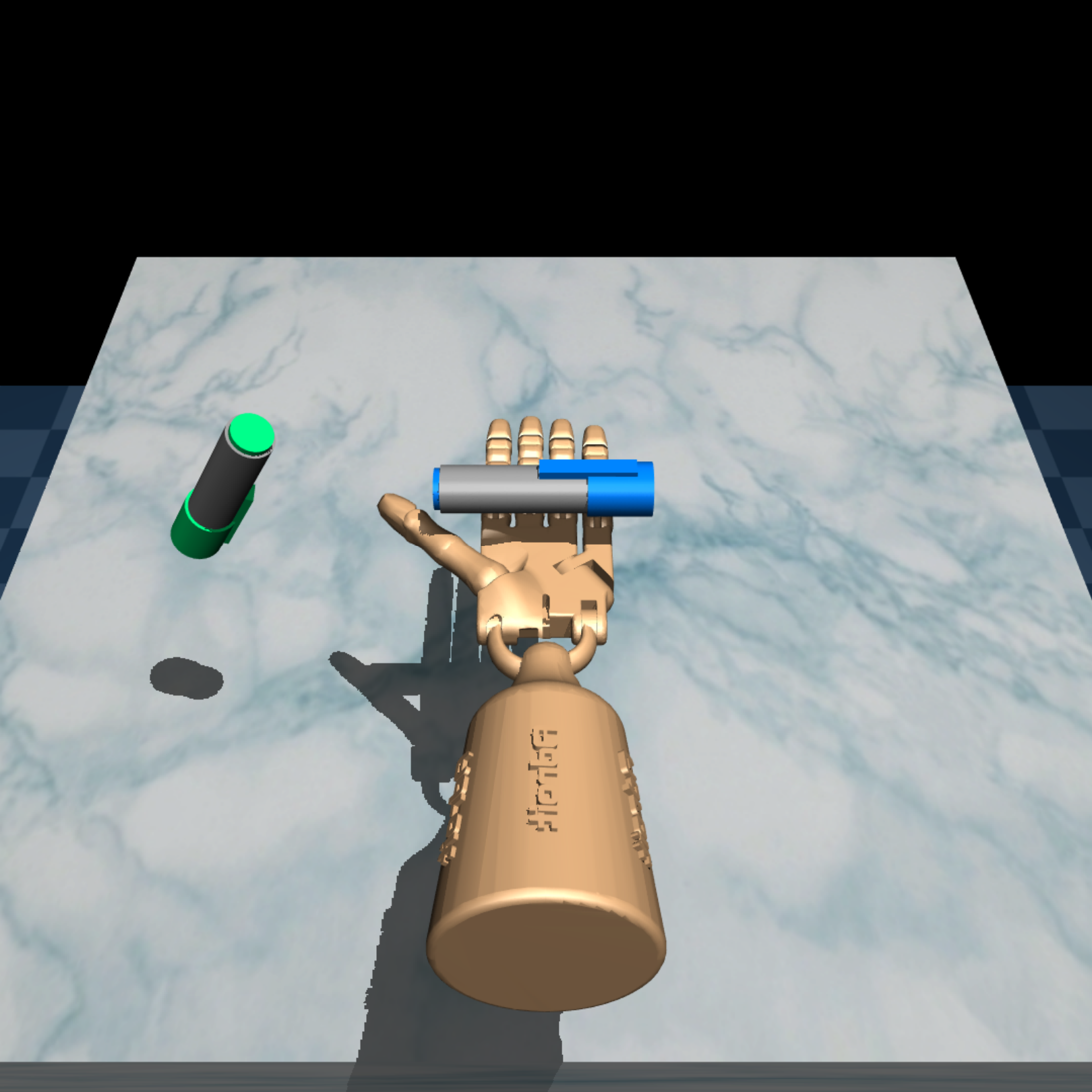}
		\caption{Adroit}
	\end{subfigure}
	\hspace{0.0005\columnwidth}
	\begin{subfigure}{0.29\columnwidth}
		\centering
		\includegraphics[width=\linewidth]{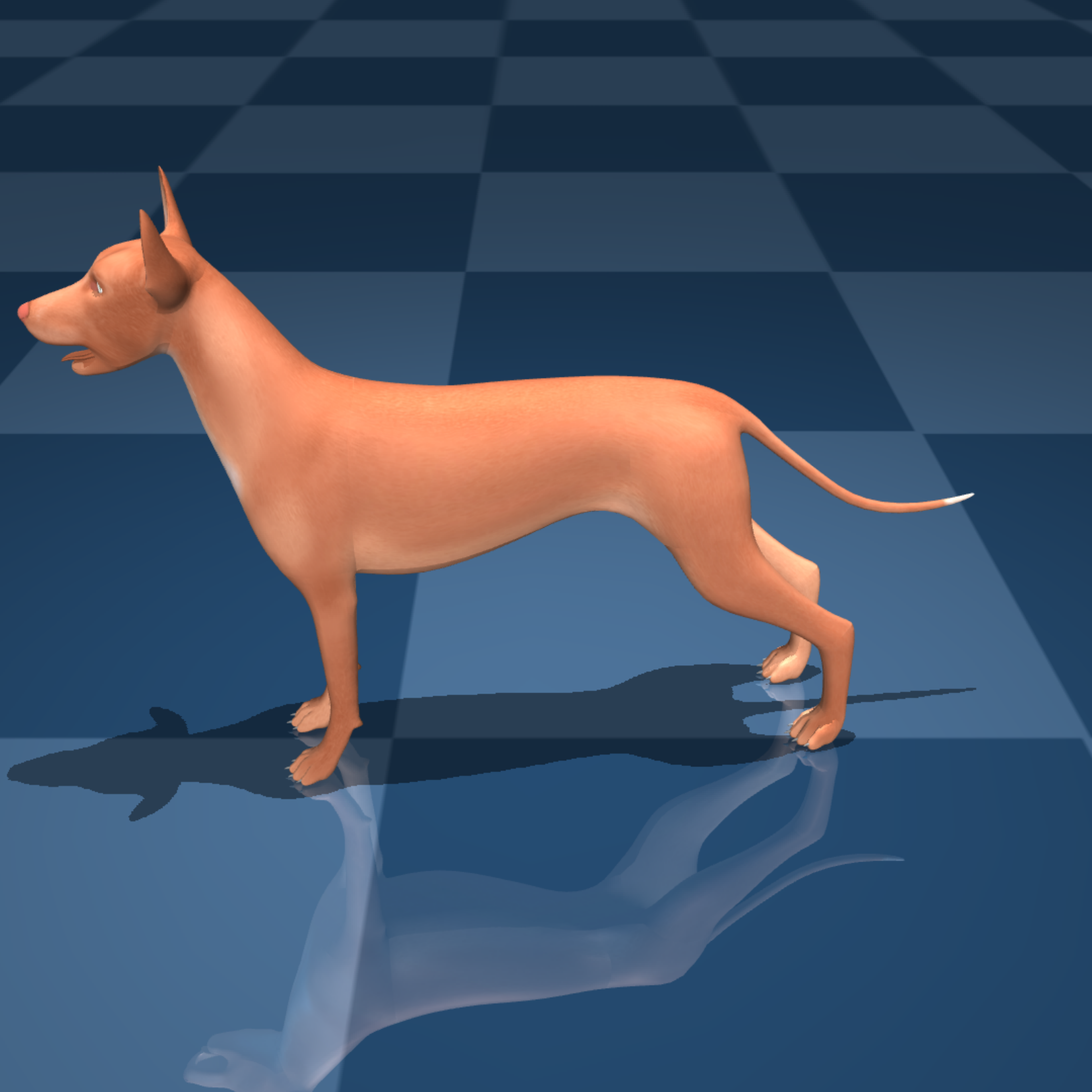}
		\caption{DMControl}
	\end{subfigure}
	\hspace{0.0005\columnwidth}
	\begin{subfigure}{0.29\columnwidth}
		\centering
		\includegraphics[width=\linewidth]{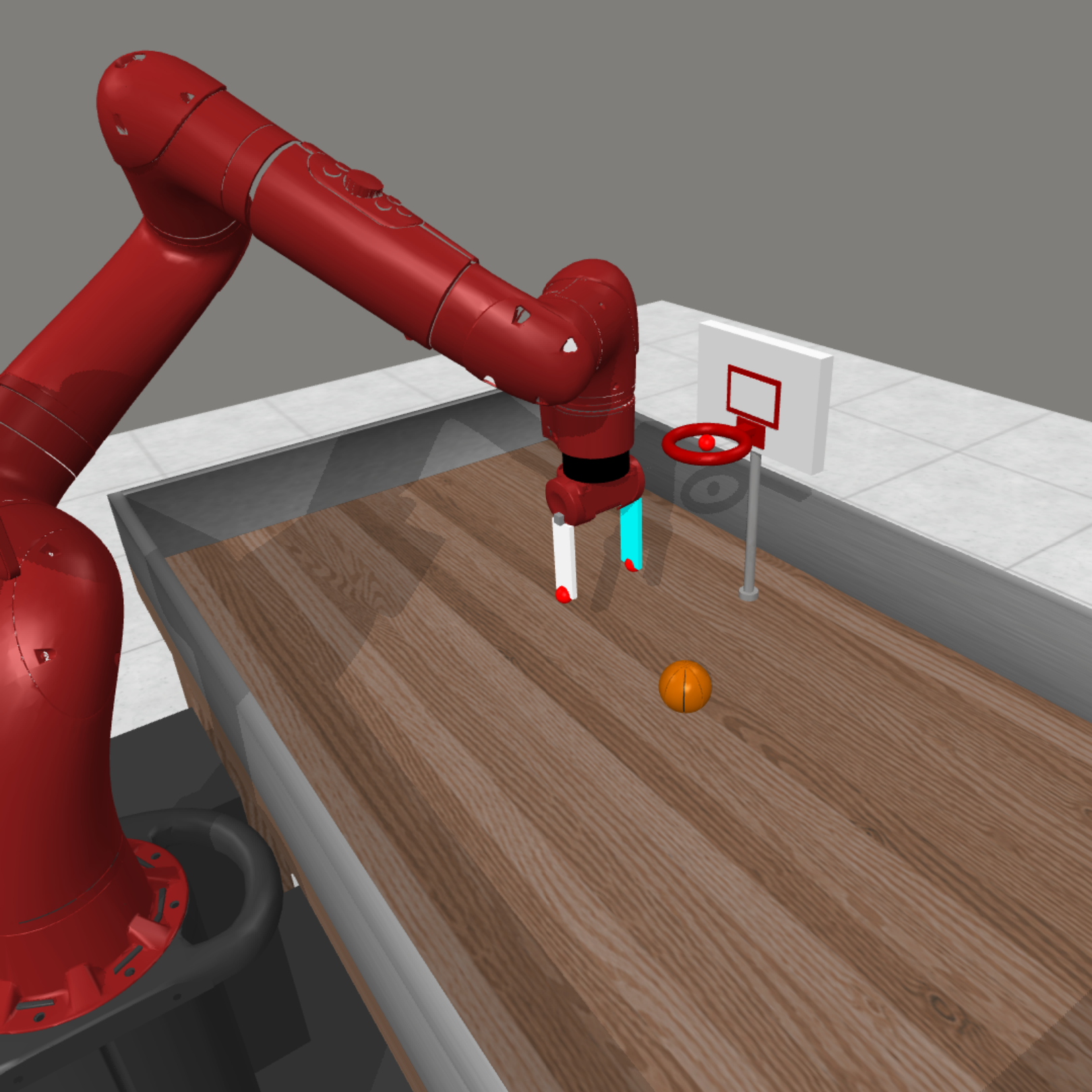}
		\caption{Meta-World}
	\end{subfigure}
	\caption{Illustrative environment views from Adroit, the DeepMind Control Suite, and Meta-World. Policies receive $84\times84$-pixel observations (Appendix~\ref{app:implementation}).}
	\label{fig:three_benchmark}
\end{figure}

\begin{figure*}[pos=b]
	\centering
	\includegraphics[width=0.32\linewidth]{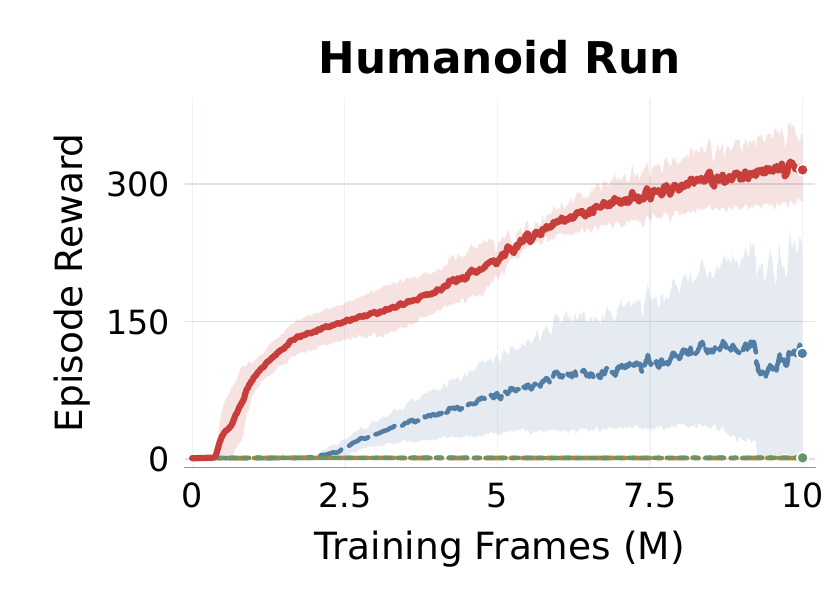}
	\hspace{0.003\linewidth}
	\includegraphics[width=0.32\linewidth]{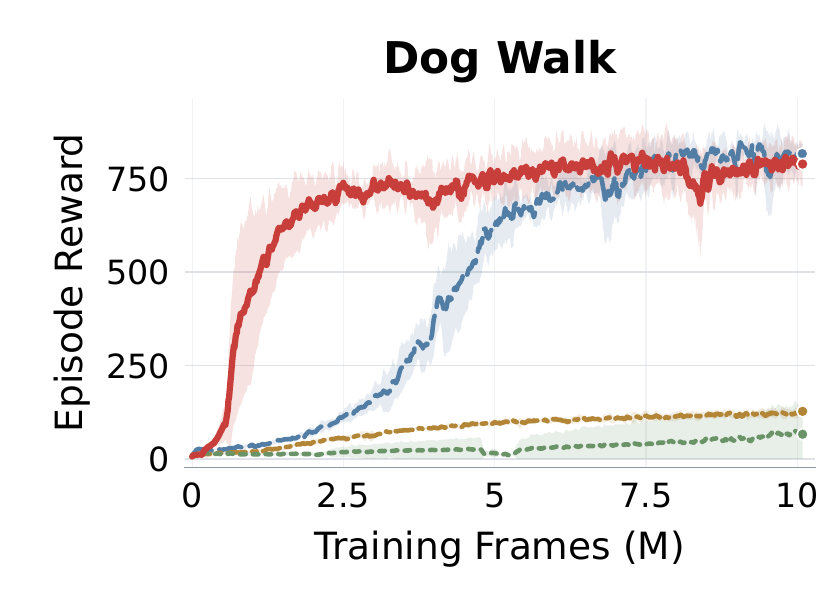}
	\hspace{0.003\linewidth}
	\includegraphics[width=0.32\linewidth]{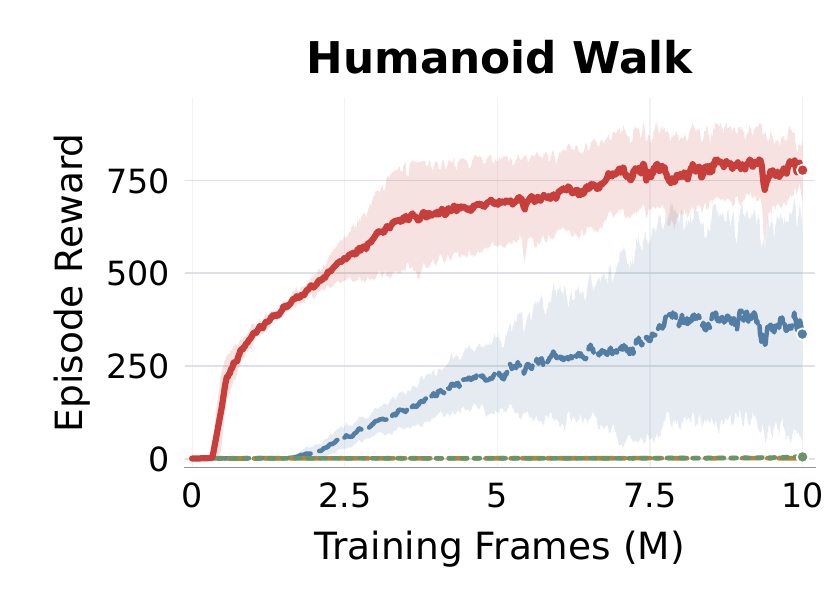}
	\\[0.5em]
	
	\includegraphics[width=0.32\linewidth]{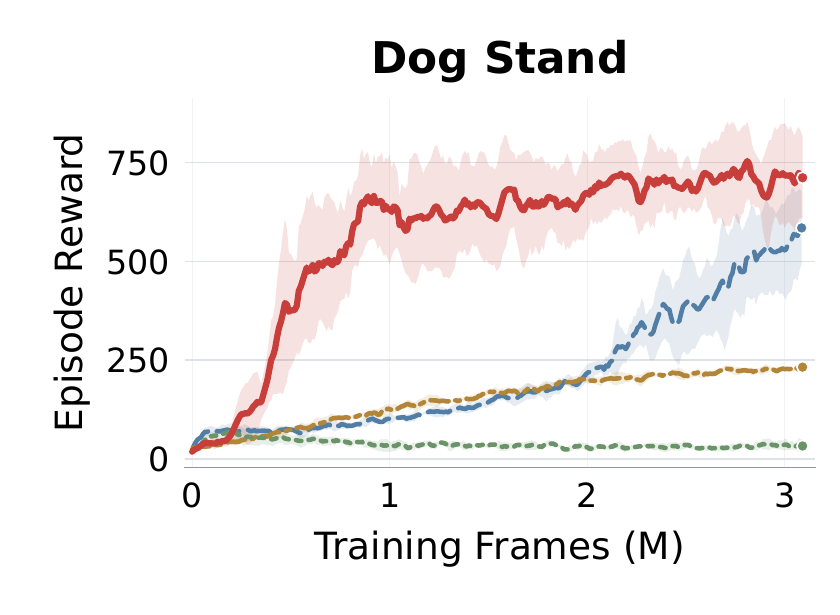}
	\hspace{0.003\linewidth}
	\includegraphics[width=0.32\linewidth]{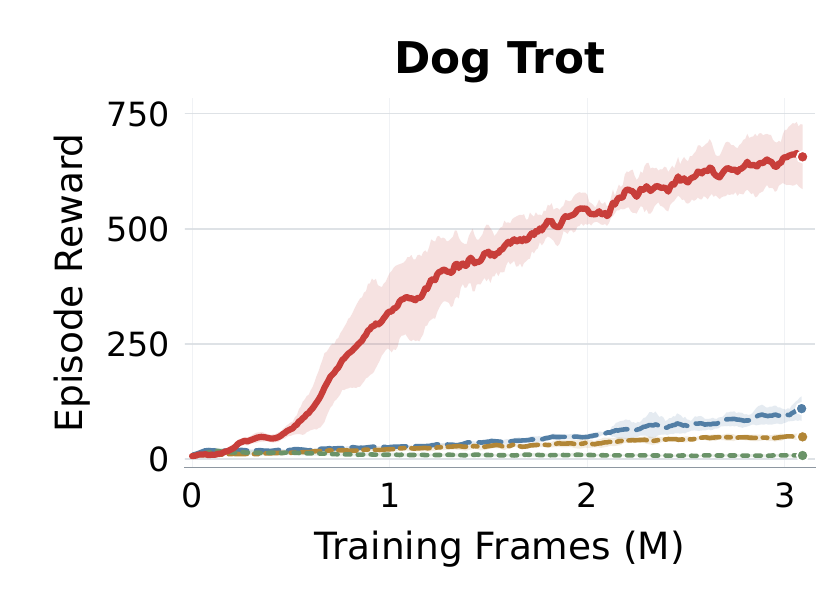}
	\hspace{0.003\linewidth}
	\includegraphics[width=0.32\linewidth]{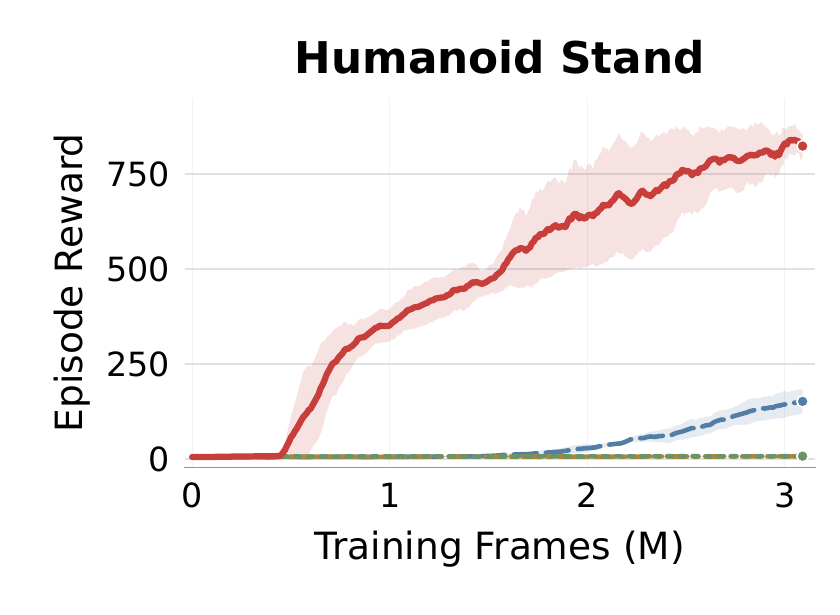}

	\par\vspace{0.1em}
	\includegraphics[width=0.5\linewidth]{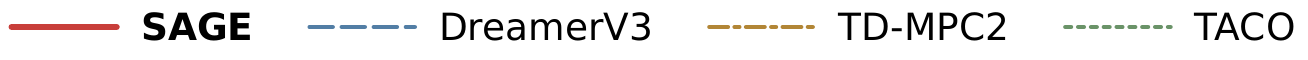}
	
	\caption{Performance of SAGE against baseline algorithms DreamerV3,
		TD-MPC2, and TACO on the DeepMind Control Suite. Results are averaged
		over four random seeds, and shaded regions indicate the standard
		deviation across seeds.}
	\label{fig:dmc_results}
\end{figure*}

\begin{figure*}[pos=t]
	\centering
	\includegraphics[width=0.241\linewidth]{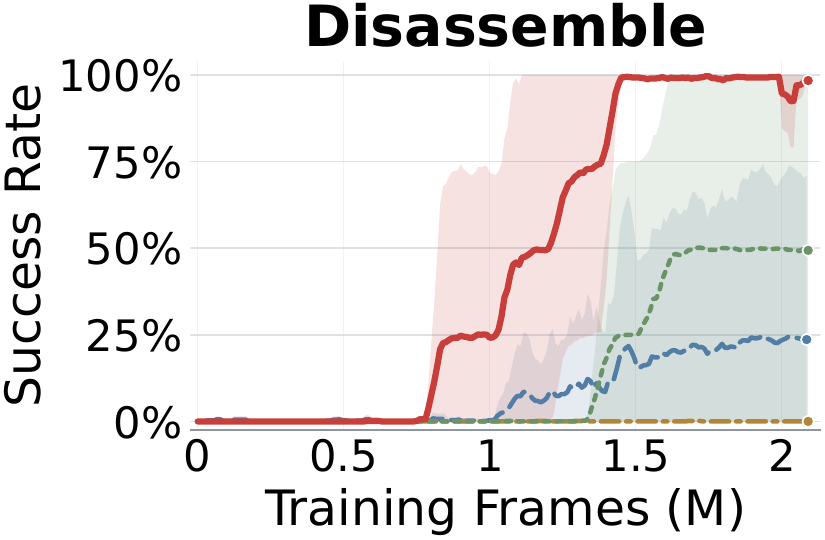}
	\hspace{0.0001\linewidth}
	\includegraphics[width=0.241\linewidth]{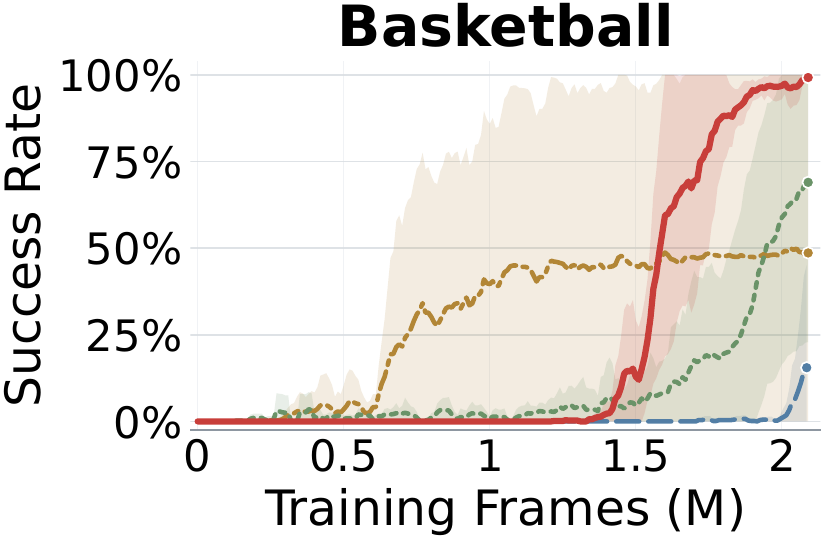}
	\hspace{0.0001\linewidth}
	\includegraphics[width=0.241\linewidth]{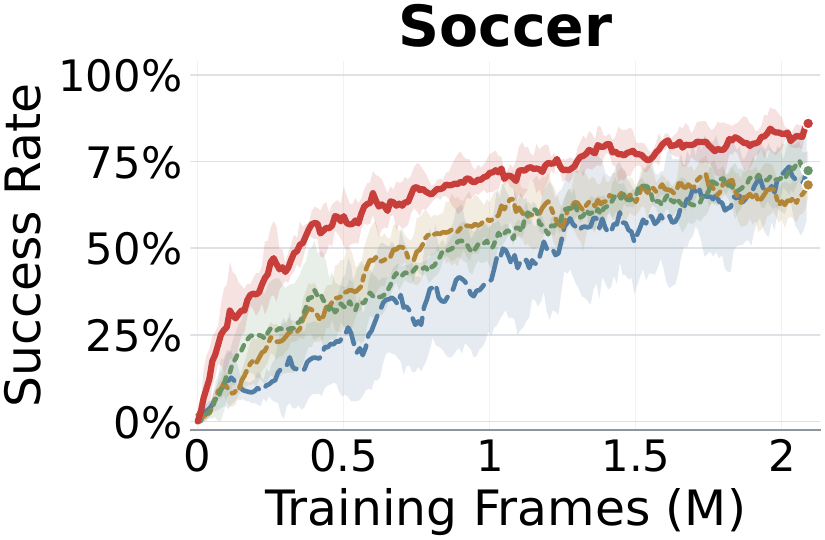}
	\hspace{0.0001\linewidth}
	\includegraphics[width=0.241\linewidth]{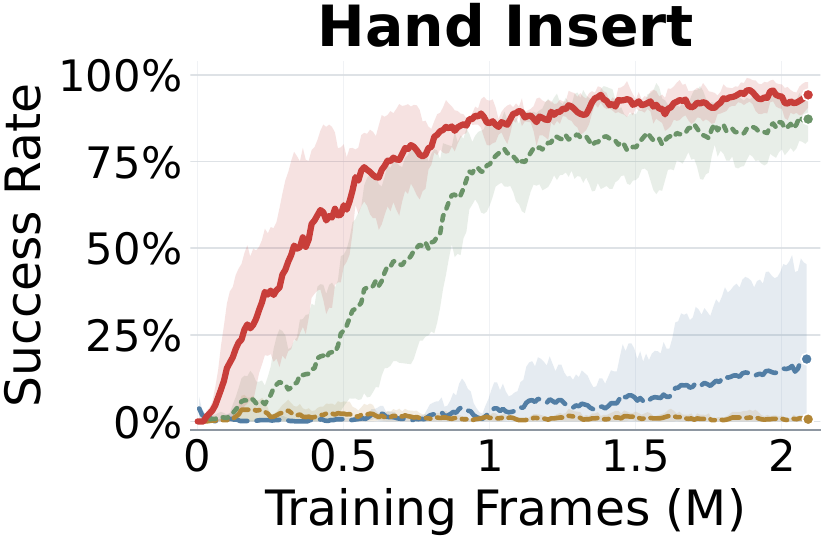}
	
	\par\vspace{0.1em}
	\includegraphics[width=0.5\linewidth]{Figures/Main_Benchmark/legend.pdf}
	
	\caption{Performance of SAGE against baseline algorithms DreamerV3, TD-MPC2, and TACO on Meta-World. Results are averaged over four random seeds, and shaded regions indicate standard deviation across seeds.}
	\label{fig:mw_results}
\end{figure*}

\begin{figure*}[pos=b]
	\centering
	\includegraphics[width=0.32\linewidth]{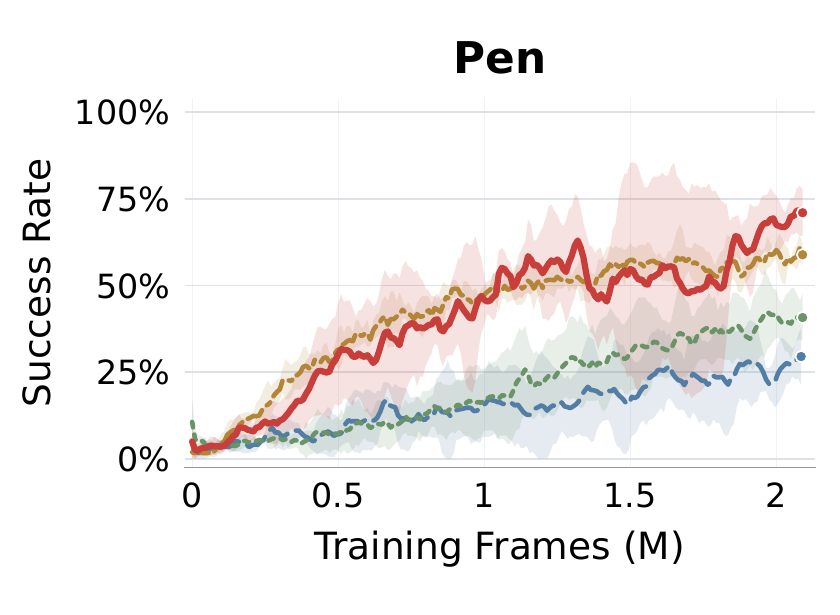}
	\hspace{0.003\linewidth}
	\includegraphics[width=0.32\linewidth]{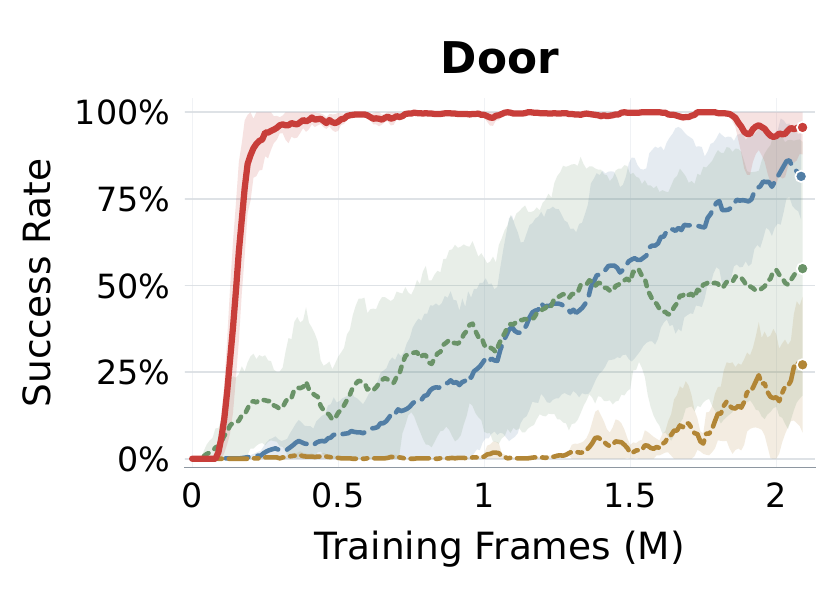}
	\hspace{0.003\linewidth}
	\includegraphics[width=0.32\linewidth]{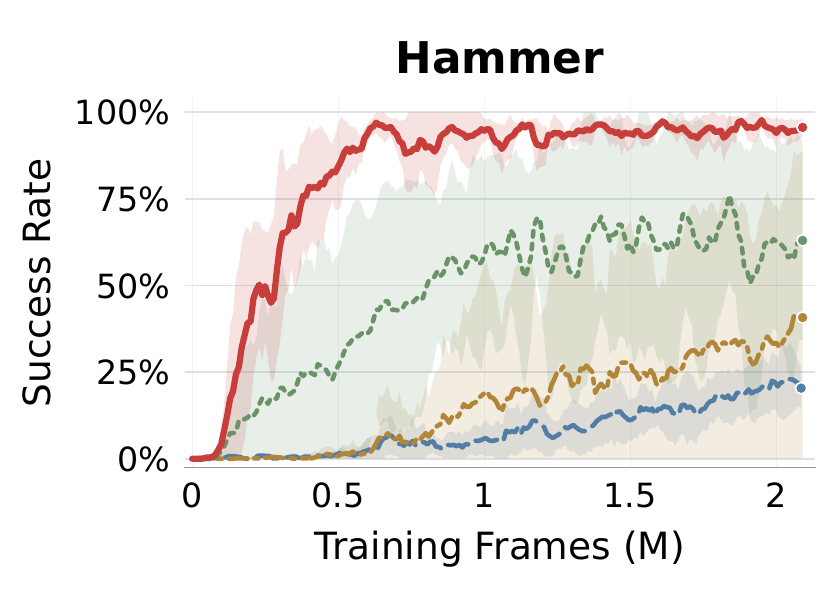}
	
	\par\vspace{0.1em}
	\includegraphics[width=0.5\linewidth]{Figures/Main_Benchmark/legend.pdf}

	\caption{Performance of SAGE against baseline algorithms DreamerV3, TD-MPC2, and TACO on Adroit. Results are averaged over four random seeds, and shaded regions indicate the standard deviation across seeds.}
	\label{fig:adroit_results}
\end{figure*}

\subsection{Progressive Behavior Handover}
\label{sec:handover}
Representation and policy transfer are learned on the replay distribution, so the source of training trajectories matters. Teacher-controlled rollouts can support early exploration, but student errors may lead to states that these rollouts seldom visit. The interaction loop in Fig.~\ref{fig:overview}(b) addresses this issue by gradually increasing student control while continuing to label every collected transition with paired state and image observations.

At training step $k$, we sample a binary selector
\begin{equation}
b_{k} \sim \mathrm{Bernoulli}(\alpha_k),
\end{equation}
where \(b_{k}=1\) selects the visual actor and \(b_{k}=0\) selects the state actor. The executed action is then sampled according to
\begin{equation}
a_t \sim
\begin{cases}
\pi_o(\cdot \mid z_t^o), & b_{k}=1,\\
\pi_s(\cdot \mid z_t^s), & b_{k}=0,
\end{cases}
\end{equation}
where the coefficient \(\alpha_k\) is scheduled as
\begin{equation}
\alpha_k
=
\alpha_{\mathrm{init}}
+
\left(\alpha_{\max}-\alpha_{\mathrm{init}}\right)
\min\left(\frac{k}{T_\alpha},1\right),
\end{equation}
in which \(0 \leq \alpha_{\mathrm{init}} \leq \alpha_{\max} \leq 1\), and \(T_\alpha\) specifies the duration of the transition. Marginalizing over the selector yields the behavior policy
\begin{equation}
\pi_{\mathrm{mix},k}(\cdot \mid z_t^s,z_t^o)
=
(1-\alpha_k)\pi_s(\cdot \mid z_t^s)
+
\alpha_k\pi_o(\cdot \mid z_t^o).
\label{eq:mix_policy}
\end{equation}
The selector uses the online state actor $\pi_s$; the EMA actor $\pi_s^{-}$ is reserved for distillation. All resulting transitions enter the same replay buffer, and paired state observations allow teacher supervision on student-generated trajectories. A terminal value $\alpha_{\max}<1$ retains teacher participation during data collection; evaluation uses the visual actor exclusively.

The coefficient $\alpha_k$ controls who generates data, whereas $\beta_k$ controls the visual critic's supervision on those data. The schedules have independently specified endpoints and durations.

\subsection{Optimization and Vision-Only Deployment}
\label{sec:optimization}
SAGE alternates environment interaction with minibatch updates from shared replay. The five losses form a coupled training procedure with specific gradient paths, summarized in Table~\ref{tab:sage_updates}. In particular, the representation objective does not adapt the state encoder through contrastive alignment, and neither actor loss updates an encoder. These choices preserve the direction of teacher supervision while allowing both branches to improve through their respective learning signals.

\begin{table}[pos=htbp]
    \centering
    \small
    \caption{Optimization paths in SAGE.}
    \label{tab:sage_updates}
    \begin{tabularx}{\linewidth}{@{}lX@{}}
        \toprule
        Objective & Updated modules \\
        \midrule
        $\mathcal L_{\mathrm{repr}}$ & $E_s,E_o,W,\{T_b,R_b\}_{b\in\{s,o\}}$ \\
        $\mathcal L_{Q_s}$ & $E_s,Q_{s,1},Q_{s,2}$ \\
        $\mathcal L_{\pi_s}$ & State actor $\pi_s$ only \\
        $\mathcal L_{Q_o}$ & $E_o,Q_{o,1},Q_{o,2}$ \\
        $\mathcal L_{\pi_o}$ & Visual actor $\pi_o$ only \\
        \bottomrule
    \end{tabularx}
    \par\smallskip
    \begin{minipage}{\linewidth}\footnotesize\raggedright
    \textit{Note.} The representation loss updates $E_s$ through state dynamics and reward prediction. All bootstrap and teacher targets are detached.
    \end{minipage}
\end{table}

Target critics and the target state actor are updated by EMA. With $\rho\in(0,1]$ denoting the update rate, their parameters follow $\theta^{-}\leftarrow(1-\rho)\theta^{-}+\rho\theta$. This smoothing and the stop-gradient targets implement the teacher supervision paths in Fig.~\ref{fig:overview}(a). Algorithm~\ref{alg:sage} in Appendix~\ref{app:code} summarizes the procedure; Appendix~\ref{Code_details} gives implementation details.

At evaluation, the training graph reduces to the image-to-action path in Fig.~\ref{fig:overview}(c):
\begin{equation}
z_t^o=E_o(o_t), \qquad a_t=\mu_o(z_t^o),
\end{equation}
so inference requires only the image encoder and visual actor. State inputs, critics, auxiliary predictors, and target networks are used exclusively during training.

\section{Experiments}
\subsection{Main Benchmark Results}
We evaluate SAGE on three visual continuous control benchmarks (Fig.~\ref{fig:three_benchmark}): DeepMind Control Suite~\citep{tassa2018deepmind} for locomotion, Meta-World~\citep{yu2020meta} for arm manipulation, and Adroit~\citep{rajeswaran2018learning} for dexterous manipulation. We compare SAGE with DreamerV3~\citep{hafner2025mastering}, TD-MPC2~\citep{hansen2024tdmpc}, and TACO~\citep{NEURIPS2023_96d00450}, representing world models with imagined rollouts, model-predictive control, and temporal contrastive learning, respectively.

\subsubsection{DeepMind Control Suite}
We evaluate SAGE on six tasks from the DeepMind Control Suite, spanning complex locomotion, contact-rich dynamics, and high-dimensional image observations. The three more challenging tasks, Humanoidrun, Humanoidwalk, and Dogwalk, are trained for 10M environment frames, whereas the remaining tasks, Dogstand, Dogtrot, and Humanoidstand, are trained for 3M frames.

As shown in Fig.~\ref{fig:dmc_results}, SAGE learns faster and achieves higher final returns than the baselines on most tasks. DreamerV3 is the strongest baseline overall. TD-MPC2 achieves lower returns in the pixel-based setting, while TACO often makes limited learning progress within the interaction budget.

\subsubsection{Meta-World}

In Meta-World, we evaluate SAGE against representative baselines on four dense-reward manipulation tasks: the challenging Basketball and Disassemble tasks, and the moderately difficult Soccer and HandInsert tasks. All tasks are trained for 2M environment frames. As shown in Fig.~\ref{fig:mw_results}, SAGE achieves the best overall performance.

The advantage is most pronounced on the two challenging tasks, where some baseline runs make little progress during training. SAGE achieves high mean success rates with lower variability across seeds, indicating more reliable learning in this setting. On Soccer and HandInsert, it also learns faster and reaches higher success rates.

\subsubsection{Adroit}
We further evaluate SAGE on three dexterous manipulation tasks from Adroit: Hammer, Door, and Pen. These tasks require controlling a 24-DoF robotic hand to perform precise object manipulation, combining high-dimensional actions, complex contact dynamics, and stringent precision requirements. All tasks are trained for 2M environment frames.

As shown in Fig.~\ref{fig:adroit_results}, SAGE substantially outperforms all baselines on Hammer and Door, achieving faster learning and higher final success rates. On Pen, its learning speed is comparable to TD-MPC2, the strongest baseline on this task, but its final success rate is higher.

\subsection{Comparison with State-Assisted Methods}
\label{sec:state_comparison}
\begin{figure*}[pos=t]
    \centering
    \includegraphics[width=0.90\linewidth,trim=0 0 0 68bp,clip]{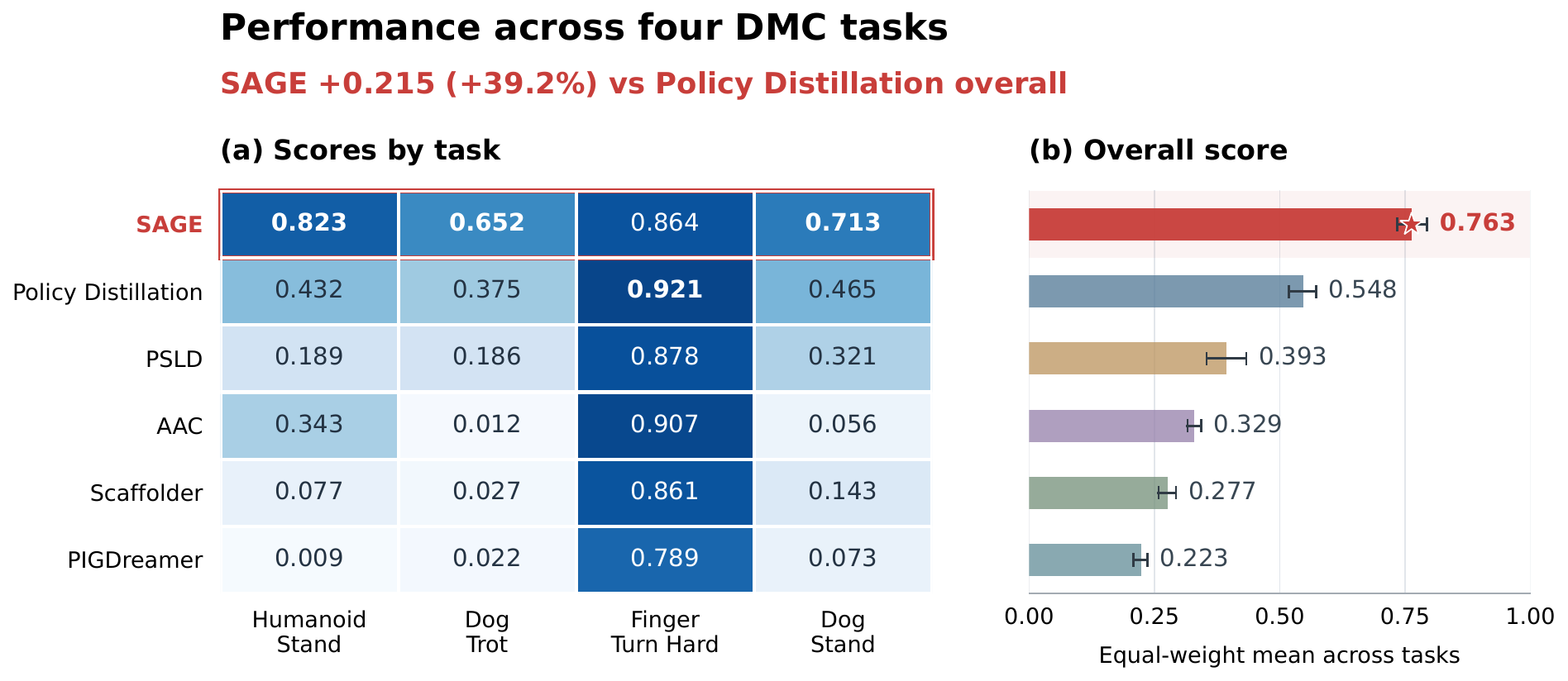}
    \caption{Final performance of SAGE and state-assisted baselines on four DeepMind Control Suite tasks. (a) Task scores are mean final returns across four seeds divided by 1,000, with the highest score in bold. Each seed's final return averages the last 20 points on a shared 10,000-frame grid up to the common cutoff for that task. Curves are linearly interpolated where needed. (b) Overall scores are the equal-weight mean of the four task scores. The 95\% percentile bootstrap intervals resample seeds independently within each task and keep the task set fixed.}
    \label{fig:state_assisted_task_results}
\end{figure*}

We compare SAGE with five state-assisted baselines on four DeepMind Control Suite tasks (Humanoid Stand, Dog Trot, Finger Turn Hard, and Dog Stand). We evaluate AAC~\citep{pinto2018asymmetric}, policy distillation~\citep{rusu2015policy}, Scaffolder~\citep{hu2024privileged}, PIGDreamer~\citep{huang2025pigdreamer}, and Privileged State Latent Distillation (PSLD), a baseline we implement for this setting. All methods have access to physical state vectors during training and use images alone at evaluation. PSLD adapts RMA's latent-substitution mechanism~\citep{kumar2021rma} by inferring the privileged state latent from images and feeding it to a shared policy at evaluation (Appendix~\ref{app:implementation}). Fig.~\ref{fig:state_assisted_task_results}(a) and (b) report final scores by task and their equally weighted mean across tasks, respectively.
As shown in Fig.~\ref{fig:state_assisted_task_results}, SAGE achieves the highest overall score, followed by policy distillation. It obtains the highest mean scores on Humanoid Stand, Dog Trot, and Dog Stand, demonstrating strong final performance across the humanoid and quadruped tasks. On Finger Turn Hard, policy distillation ranks first and several other state-assisted methods also obtain high returns, indicating that the relative ranking remains task-dependent.

With physical states available to all methods, the differences in aggregate performance suggest that how state information is used matters. The ablation study examines the contributions of SAGE's components.

\begin{figure}[pos=htbp]
    \centering
    \includegraphics[width=0.24\columnwidth]{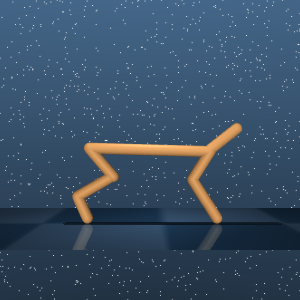}
    \hfill
    \includegraphics[width=0.24\columnwidth]{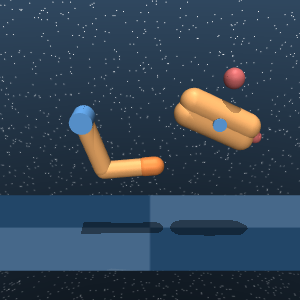}
    \hfill
    \includegraphics[width=0.24\columnwidth]{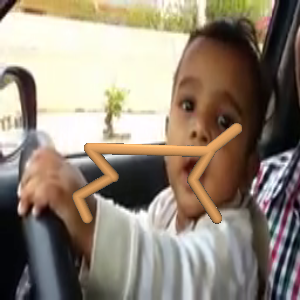}
    \hfill
    \includegraphics[width=0.24\columnwidth]{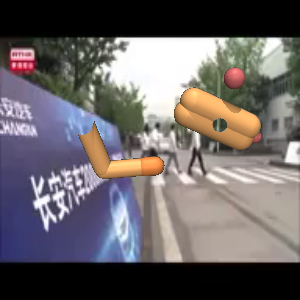}
    \caption{Illustrative environment views for Cheetah Run and Finger Turn Hard under default rendering (left pair) and distracting backgrounds (right pair). These panels illustrate the environments; the policies receive $84\times84$-pixel observations.}
    \label{fig:noise_dmc}
\end{figure}
\subsection{Robustness to Visual Distractions}
We evaluate robustness to dynamic video backgrounds on Cheetah Run and Finger Turn Hard (Fig.~\ref{fig:noise_dmc}). The distraction configurations use background videos containing a total of either 1,000 or 50,000 frames. SimSR~\citep{zang2022simsr} and TACO~\citep{NEURIPS2023_96d00450} are evaluated under both configurations, whereas SAGE is evaluated only under the 50,000-frame configuration. All runs use the same training budget, and we compare their final episodic returns.

\begin{figure}[pos=t]
	\centering
	\includegraphics[width=0.487\columnwidth]{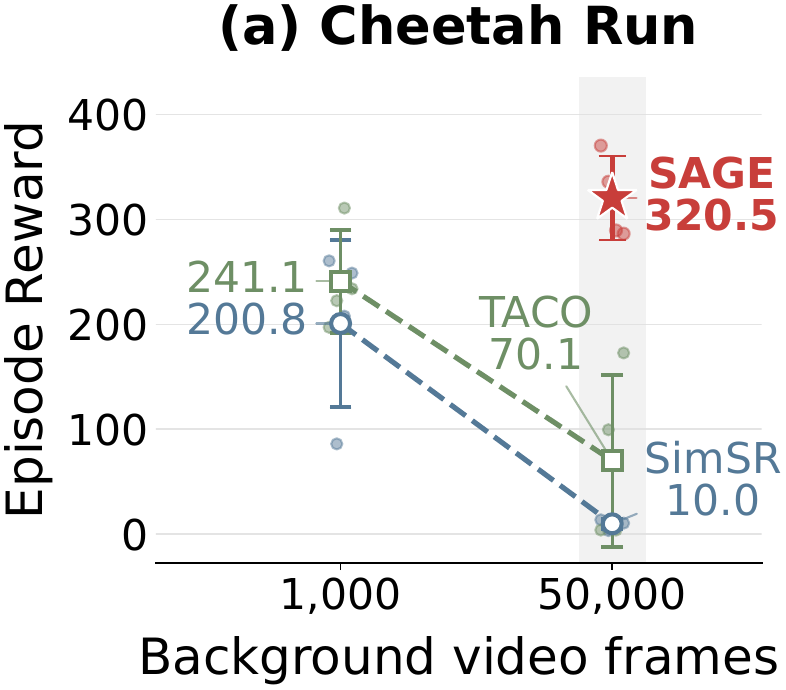}
	\hspace{0.001\linewidth}
	\includegraphics[width=0.487\columnwidth]{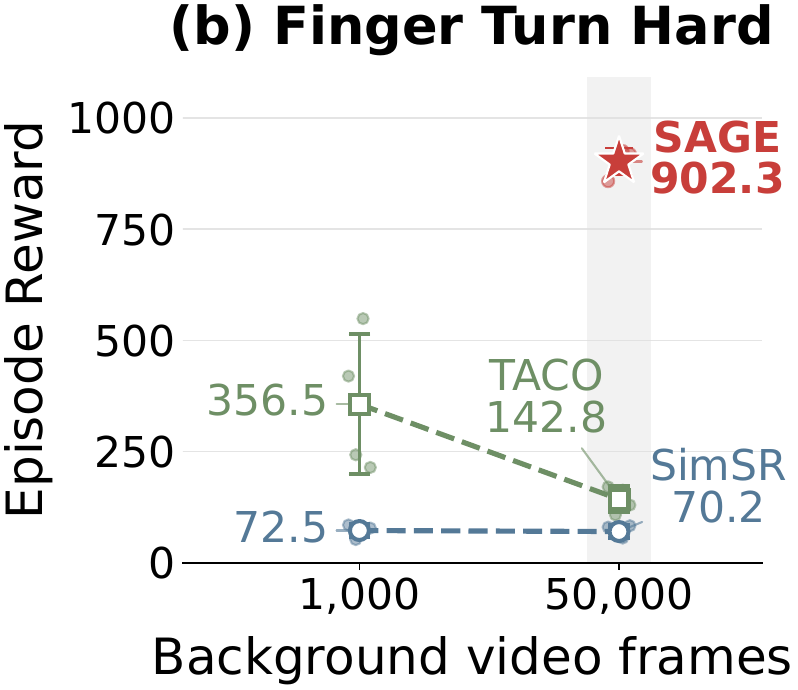}
	\par\vspace{0.1em}
	\includegraphics[width=0.99\linewidth]{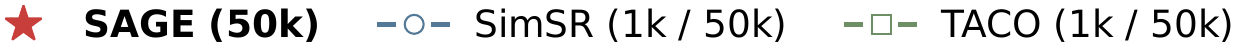}

    \caption{Final performance under dynamic background distractions on (a) Cheetah Run and (b) Finger Turn Hard. The horizontal axis denotes the total number of frames in the background videos; the vertical axis reports final episodic return. Large markers and error bars indicate the mean and standard deviation across four random seeds, respectively; small dots show per-seed final returns.}
    \label{fig:noise_result}
\end{figure}

\begin{figure*}[pos=t]
    \centering
    \includegraphics[width=0.99\linewidth]{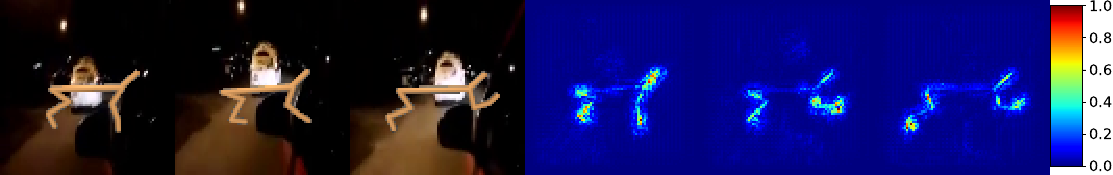}
    \caption{Visual observations and corresponding SAGE heatmaps for three temporally ordered frames from one Cheetah Run episode with dynamic background distractions. Each observation panel shows an actual $84\times84$-pixel input frame, and each heatmap is derived from the corresponding observation on the same spatial grid. Brighter regions indicate greater pixel-level contributions to the learned visual representation.}
    \label{fig:hot}
\end{figure*}

\begin{figure*}[pos=t]
	\centering
	\includegraphics[width=0.90\linewidth,trim=0 0 0 24bp,clip]{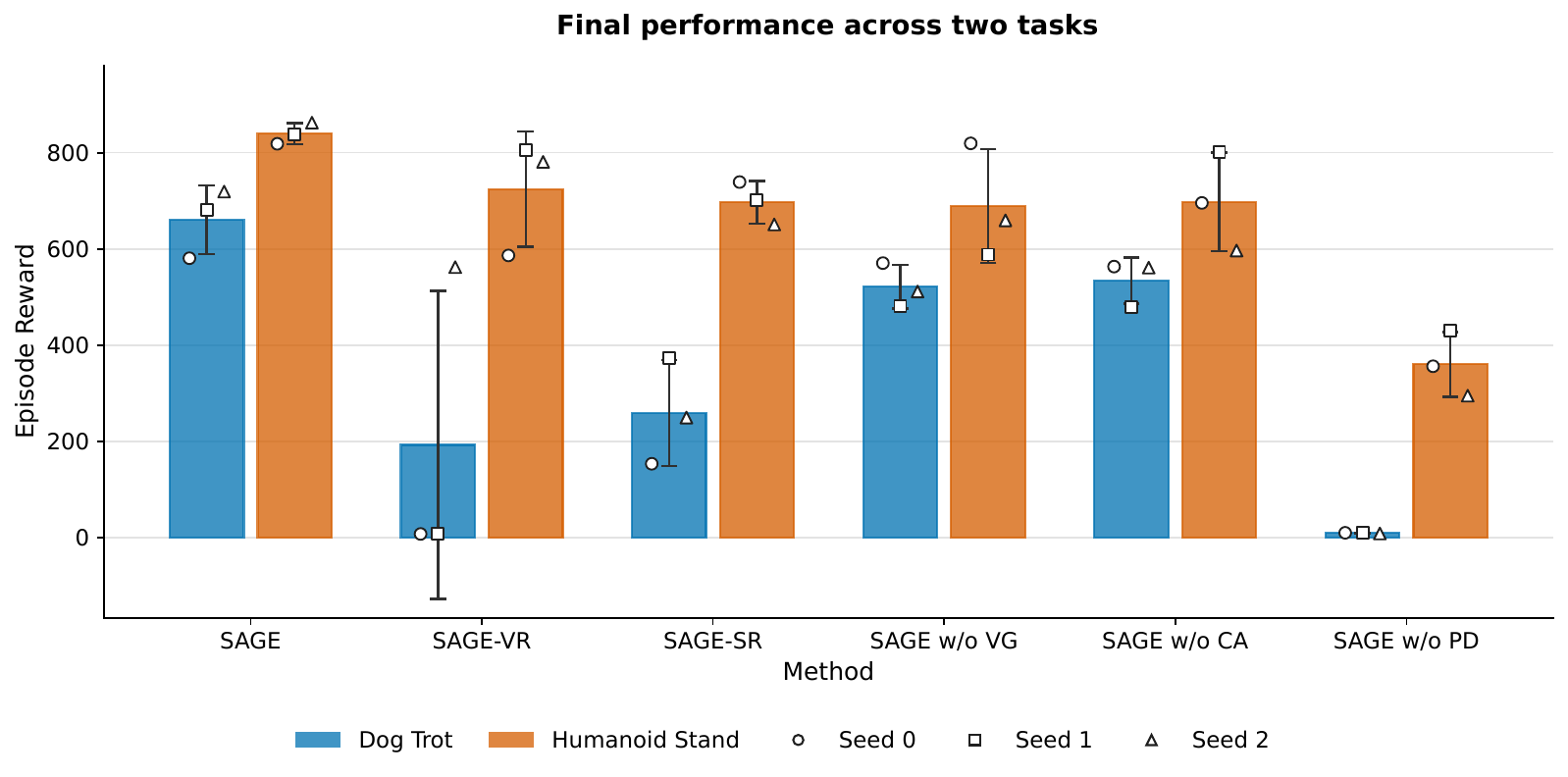}
	\caption{Final returns on Dog Trot and Humanoid Stand. Each seed's score averages the last 20 evaluations up to 3M environment frames. Bars and error bars show the mean and standard deviation across three seeds; markers indicate individual seeds.}
	\label{fig:Ablation}
\end{figure*}

Fig.~\ref{fig:noise_result} shows that increasing the background video frame count from 1,000 to 50,000 reduces the baselines' mean final returns. The decrease is pronounced for TACO on both tasks and for SimSR on Cheetah Run; on Finger Turn Hard, SimSR performs poorly under both configurations, with little change between them. These results indicate that the larger background video frame count poses a greater robustness challenge for the baselines in this experimental setting.

Even with 50,000 background video frames, SAGE achieves higher mean final returns on both tasks than either baseline with 1,000 frames. Its advantage is larger under the shared 50,000-frame configuration. These comparisons provide evidence of SAGE's robustness in the more demanding distraction setting. Because background videos alter visual appearance without changing the underlying physical state, state--vision alignment provides a plausible mechanism for preserving control-relevant information despite these distractions.

Heatmaps in Fig.~\ref{fig:hot} provide complementary qualitative evidence: SAGE's responses concentrate on the agent and task-relevant physical components, with weaker activation in the distracting background. For a direct comparison, SAGE, SimSR, and TACO use the same three noisy observations and heatmap-generation procedure (Figs.~\ref{fig:hot} and~\ref{fig:hot_appendix}). SimSR's background-sensitive responses and TACO's coarse agent localization are shown in Appendix~\ref{app:heatmap_baselines}.

\subsection{Ablation Study}
We compare SAGE with five variants on Dog Trot and Humanoid Stand to assess progressive policy handover, value guidance, contrastive alignment, and policy distillation. Each variant retains both training branches and changes only the specified mechanism. All other training settings remain unchanged, and evaluation uses image observations only.

\textbf{SAGE-VR} (Visual-only Rollouts) and \textbf{SAGE-SR} (State-only Rollouts) collect all training transitions using the visual and state-based policies, respectively, replacing progressive policy handover. \textbf{SAGE w/o VG} (Value Guidance) removes state-to-visual Q-value guidance and trains the visual critic solely with its Bellman TD loss. \textbf{SAGE w/o CA} (Contrastive Alignment) removes the asymmetric InfoNCE loss while retaining auxiliary dynamics and reward prediction. \textbf{SAGE w/o PD} (Policy Distillation) replaces visual policy distillation with direct maximization of the visual critic's Q-values.

As shown in Fig.~\ref{fig:Ablation}, SAGE achieves the highest mean return on both tasks, outperforming all five variants. The lower returns of SAGE-VR and SAGE-SR support the benefit of progressively transferring rollout control from the state-based policy to the visual policy. On Dog Trot, two of the three visual-only rollout seeds finish near zero return, while the third reaches a substantially higher return. Removing value guidance or contrastive alignment also reduces returns, supporting the contributions of value supervision and cross-modal representation alignment. Removing policy distillation causes the largest degradation on both tasks, with near-zero final returns on Dog Trot. This suggests that state-based policy distillation provides a more effective learning signal for the visual actor than direct visual-critic optimization in these tasks.

\raggedbottom
\setlength{\textfloatsep}{20pt plus2pt minus4pt}
\subsection{Comparison with State-Based SAC}
\begin{figure}[pos=t]
	\centering
	\includegraphics[width=0.95\columnwidth]{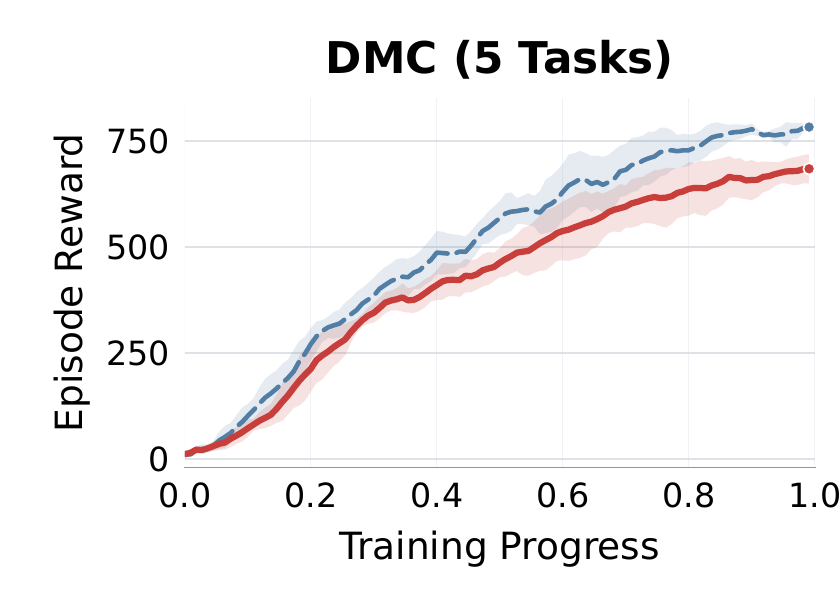}
	\par\vspace{0.1em}
	\includegraphics[width=0.78\columnwidth]{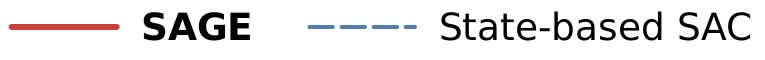}

	\caption{Aggregate learning curves comparing SAGE with state-based SAC on five DeepMind Control Suite tasks. For each seed, task returns are averaged across tasks; lines and shaded regions indicate the mean and one standard deviation over four seeds, respectively.}
	\label{fig:5DMC_tasks_SAC}
\end{figure}
We further compare SAGE with state-based SAC~\citep{haarnoja2018soft} on five tasks. SAC directly observes compact physical states for control, whereas SAGE uses only images at test time. As shown in Fig.~\ref{fig:5DMC_tasks_SAC}, SAGE reaches approximately 85\% of SAC's final aggregate return.

The gap varies by task. SAGE comes close to SAC on Finger Turn Hard and Humanoid Stand, with larger differences on Humanoid Run, Dog Stand, and Dog Trot (Appendix~\ref{app:state_based_task_results}). State-based SAC provides a reference for control with direct access to physical states. The observed gap compares complete learning systems with different observations and policy-learning objectives.


\section{Conclusion and Future Work}
We presented SAGE, a state-assisted visual reinforcement learning framework that uses compact physical state vectors during training while requiring only image observations at deployment. SAGE coordinates state--vision contrastive alignment, auxiliary dynamics and reward prediction, policy and value distillation, and progressive policy handover. Experiments on challenging visual control tasks show faster convergence and better final performance than standard visual RL baselines.

SAGE relies on the available state vector \(s_t\) to retain information about the underlying state \(x_t\) that the teacher needs to learn its policy and estimate action values. One direction is to test how the learned visual policy responds when the teacher receives noisy measurements or only a subset of state variables. Varying the available state components would help identify which information is most useful for representation alignment and which is needed for reliable action or value targets.

\begingroup
\patchcmd{\section}{15pt}{2pt}{}{}
\section*{CRediT authorship contribution statement}
\begingroup
\small
\setlength{\baselineskip}{10pt}
\noindent\textbf{Xiaosong Jing:} Conceptualization, Methodology,
Software, Validation, Formal analysis, Investigation, Data curation,
Visualization, Writing -- original draft, Writing -- review \& editing.\par\nopagebreak[4]
\noindent\textbf{Zeyu Wang:} Conceptualization, Methodology,
Writing -- original draft, Writing -- review \& editing.\par\nopagebreak[4]
\noindent\textbf{Yan Zhang:} Supervision.\par\nopagebreak[4]
\noindent\textbf{Jiamu Liu:} Validation, Investigation, Data curation,
Visualization, Writing -- original draft.\par\nopagebreak[4]
\noindent\textbf{Mingzhong Wang:} Writing -- original draft.\par\nopagebreak[4]
\noindent\textbf{Xin Li:} Supervision, Investigation,
Writing -- review \& editing.\par
\endgroup

\section*{Declaration of competing interest}
The authors declare that they have no known competing financial interests
or personal relationships that could have appeared to influence the work
reported in this paper.

\section*{Funding}
This research did not receive any specific grant from funding agencies
in the public, commercial, or not-for-profit sectors.

\section*{Declaration of generative AI and AI-assisted technologies in the manuscript preparation process}
During the preparation of this manuscript, the authors used Codex (OpenAI)
to assist with text preparation and improve language and readability.
AI assistance was limited to manuscript text preparation. After using
this tool, the authors reviewed and edited the content as needed and
take full responsibility for the content of the published article.
\par
\endgroup

\par
\raggedbottom
\setlength{\textfloatsep}{20pt plus2pt minus4pt}
\setlength{\dbltextfloatsep}{20pt plus2pt minus4pt}
\setlength{\intextsep}{12pt plus2pt minus2pt}
\setlength{\dblfloatsep}{12pt plus2pt minus2pt}
\nobalance
\brokenpenalty=10000
\renewcommand{\dbltopfraction}{.9}
\setcounter{dblbotnumber}{2}
\makeatletter
\let\@dbflt\sageOriginalDbflt
\makeatother
\bibliographystyle{elsarticle-num-names}
\bibliography{references}
\clearpage

\documentclass[cas-dc-sample.tex]{subfiles}

\ifSubfilesClassLoaded{%
  \usepackage{xr-hyper}
  \externaldocument[main-][nocite]{cas-dc-sample}%
}{}

\begin{document}
\ifSubfilesClassLoaded{\twocolumn}{}
\newcommand{\mainEqref}[1]{%
  \ifSubfilesClassLoaded{\eqref{main-#1}}{\eqref{#1}}}
\appendix
\numberwithin{equation}{section}
\numberwithin{figure}{section}
\numberwithin{table}{section}
\numberwithin{algorithm}{section}
\renewcommand{\thelstlisting}{\thesection.\arabic{lstlisting}}
\makeatletter
\@addtoreset{lstlisting}{section}
\makeatother
\setcounter{secnumdepth}{3}

\section{Pseudocode}
\label{app:code}
The overall training procedure is summarized in Algorithm~\ref{alg:sage}. The method maintains a state branch and a visual branch during training. The state branch is used to accelerate learning and provide guidance for the visual branch, while the final deployed policy depends only on image observations.

\begin{algorithm*}[t]
\small
\caption{Training and Deployment of SAGE}
\label{alg:sage}
\begin{algorithmic}[1]
\STATE Initialize encoders $E_s,E_o$, bilinear projection $W$, auxiliary predictors $T_s,T_o,R_s,R_o$, actors $\pi_s,\pi_o$, critics $\{Q_{b,i}\}_{b\in\{s,o\},\,i\in\{1,2\}}$, and replay buffer $\mathcal D$
\STATE Initialize target critics: $Q_{b,i}^{-}\leftarrow Q_{b,i},\ b\in\{s,o\},\ i\in\{1,2\}$
\STATE Initialize target state actor: $\pi_s^{-}\leftarrow\pi_s$
\STATE Reset the environment and set the environment timestep $t\leftarrow 0$

\FOR{k=0 to K-1}
    \STATE Calculate training-step-dependent coefficients $\alpha_k$, $\beta_k$, and $\sigma_k$
    \STATE Observe the current state vector $s_t$ and image observation $o_t$
    \STATE Compute the paired latent representations $z_t^s=E_s(s_t),\ z_t^o=E_o(o_t)$
    \STATE Sample an action from $\pi_{\mathrm{mix},k}$ in Eq.~\mainEqref{eq:mix_policy}
    \STATE Execute $a_t$ and receive $r_t,\ (s_{t+1},o_{t+1}),\ d_t$
    \STATE Store the transition $(s_t,o_t,a_t,r_t,s_{t+1},o_{t+1},d_t)$ in $\mathcal D$
    \IF{$d_t=1$}
        \STATE Reset the environment and set $t\leftarrow 0$
    \ELSE
        \STATE Set $t\leftarrow t+1$
    \ENDIF

    \STATE Sample a minibatch $\mathcal B$ from $\mathcal D$

    \STATE Update $\{E_s,Q_{s,1},Q_{s,2}\}$ using $\mathcal L_{Q_s}$ in Eq.~\mainEqref{Loss_Qs}

    \STATE Update $\{E_o,Q_{o,1},Q_{o,2}\}$ using $\mathcal L_{Q_o}$ in Eq.~\mainEqref{Loss_Qo}

    \STATE Update only $\pi_s$ using $\mathcal L_{\pi_s}$ in Eq.~\mainEqref{loss_pis}

    \STATE Update only $\pi_o$ using $\mathcal L_{\pi_o}$ in Eq.~\mainEqref{Loss_pio}

    \STATE Soft-update the target critics: $\theta_{Q_{b,i}^{-}}\leftarrow(1-\rho)\theta_{Q_{b,i}^{-}}+\rho\theta_{Q_{b,i}},\ b\in\{s,o\},\ i\in\{1,2\}$

    \STATE Soft-update the target state actor: $\theta_{\pi_s^{-}}\leftarrow(1-\rho)\theta_{\pi_s^{-}}+\rho\theta_{\pi_s}$
    \STATE Update $\{E_s,E_o,W,T_s,T_o,R_s,R_o\}$ using $\mathcal L_{\mathrm{repr}}$ in Eq.~\mainEqref{repr_loss}
\ENDFOR
\STATE Discard all training-only and state-dependent modules
\STATE Deploy the deterministic vision-only policy: $a_t=\mu_o(E_o(o_t))$
\end{algorithmic}
\end{algorithm*}

\section{Implementation Details}\label{app:implementation}
Visual policies receive $84\times84$-pixel image observations with three stacked frames. The environment views in Figs.~\ref{fig:three_benchmark} and~\ref{fig:noise_dmc} are provided for illustration. In contrast, each observation panel in Figs.~\ref{fig:hot} and~\ref{fig:hot_appendix} shows an actual $84\times84$-pixel input frame, and each accompanying heatmap visualizes the response on the same spatial grid. Table~\ref{tab:hyperparameters} lists the hyperparameters of SAGE, including task- and domain-specific settings.
\begin{table}[pos=t]
\centering
\footnotesize
\caption{Default hyperparameters in experiments.}
\label{tab:hyperparameters}
\renewcommand{\arraystretch}{0.94}
\begin{tabularx}{\linewidth}{@{}>{\raggedright\arraybackslash}p{0.34\linewidth}X@{}}
\toprule 
\textbf{Parameter} & \textbf{Setting} \\
\midrule
Image shape & (84,84) \\
Stacked frames & 3 \\
Replay buffer size & $10^6$ \\
Action repeat & 2 \\
Seed frames  & 4000 \\
Exploration steps & 2000 \\
$n$-step returns & 3 \\
Batch size & 1024 \\
Discount $\gamma$ & 0.99 \\
Optimizer & Adam \\
Learning rate & $8\times10^{-5}$ (Dogwalk,\\&Humanoidrun, Humanoidwalk)\\ 
& $10^{-4}$ (Otherwise)\\
Update frequency & 2 \\
Soft update rate  & 0.01 \\
Features dimension & 100 (DMControl Dog Domain) \\
& 50 (Others) \\
Hidden dimension & 1024 \\

Linear std clip & 0.3 \\
Linear std schedule & (1.0, 0.1, 2000000) (Dogwalk,\\&Humanoidrun, Humanoidwalk)\\ 

&(1.0,0.1,1200000) (Adroit) \\
&(1.0,0.1,800000) (Otherwise) \\

Linear \(\alpha\) schedule & (0.1,0.5,2000000) (Dogwalk,\\&Humanoidrun, Humanoidwalk) \\
&(0.1,0.5,1200000) (Adroit) \\
&(0.1,0.5,800000) (Otherwise) \\

 Linear \(\beta\) schedule & (0.1,0.7,2000000) (Dogwalk,\\&Humanoidrun, Humanoidwalk) \\
&(0.1,0.7,1200000) (Adroit) \\
 &(0.1,0.7,800000) (Otherwise) \\
\bottomrule
\end{tabularx}
\end{table}
\paragraph{PSLD baseline.}
Privileged State Latent Distillation (PSLD) is our visual adaptation of RMA's latent-substitution mechanism~\citep{kumar2021rma}. During training, a shared policy receives visual features and an encoding of the privileged physical state. A visual predictor regresses the state latent from images using a mean-squared-error loss. Policy learning, latent distillation, and auxiliary representation learning alternate within a single training run. At evaluation, the same policy receives the image-derived latent in place of the privileged state latent and acts from images alone. Original RMA trains its base controller before fitting an adaptation module to regress environmental latents from histories of robot states and actions. The released plotting data retain the key \texttt{RMA} for PSLD.

\section{Additional Heatmap Comparisons}
\label{app:heatmap_baselines}
We provide additional heatmap visualizations for TACO and SimSR under the same distracting-background configuration used in the main paper. The comparisons in Figs.~\ref{fig:hot} and~\ref{fig:hot_appendix} use exactly the same three noisy image observations and an identical heatmap-generation procedure for all three methods.

As shown in Fig.~\ref{fig:hot_appendix}, SimSR exhibits spatially disorganized activation, with prominent hotspots scattered across task-irrelevant background regions and poor correspondence to the agent's body across the three frames. These patterns indicate that its responses are strongly affected by the dynamic background distractions and fail to consistently localize the agent. TACO exhibits more structured activation and can roughly attend to the agent region, but its responses remain blurry and poorly aligned with the agent boundaries, capturing only a coarse estimate of the agent location. Compared with SAGE's agent-centered responses in Fig.~\ref{fig:hot}, these qualitative visualizations suggest that both baselines are less effective at separating task-relevant visual information from background distractions under severe visual interference.
\begin{figure}[pos=t]
    \centering
    \includegraphics[width=0.99\columnwidth]{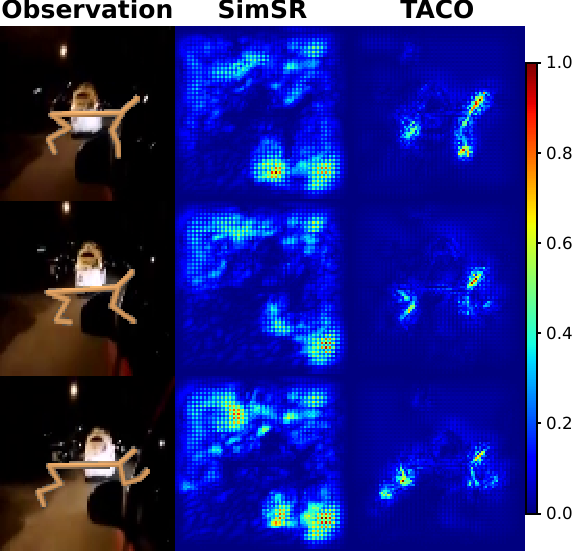}
    \caption{Heatmap visualizations of SimSR and TACO on Cheetah Run with dynamic video background distractions, using the same noisy observations and heatmap-generation procedure as Fig.~\ref{fig:hot}. Rows from top to bottom correspond to the observation panels in Fig.~\ref{fig:hot} from right to left. Observation and heatmap panels share the native $84\times84$ spatial grid.}
    \label{fig:hot_appendix}
\end{figure}

\section{Mutual Information Analysis}
\label{app:Mutual}
To further examine whether SAGE improves the alignment between visual and state representations during training, we report the InfoNCE-based mutual information lower bound on the three Adroit tasks, together with the corresponding task success rates. Following the standard interpretation of the InfoNCE objective, the lower bound is computed as
\begin{equation}
	\widehat{I}_{\mathrm{NCE}}(z^o; z^s)
	=
	\log(N) - \mathcal{L}_{\mathrm{NCE}},
\end{equation}
where $N$ denotes the number of candidates used in the contrastive objective. Here, $N=1024$, and $\mathcal{L}_{\mathrm{NCE}}$ is obtained from the NCE loss recorded during training. As shown in Fig.~\ref{fig:mi_adroit}, the estimated lower bound increases rapidly during early training and subsequently stabilizes at a high level, while the success rate generally improves over the course of training. These trends provide additional evidence of improved state--vision representation alignment and are consistent with the image encoder capturing more task-relevant information from high-dimensional observations.

\begin{figure}[pos=t]
	\centering
	\includegraphics[width=0.99\columnwidth]{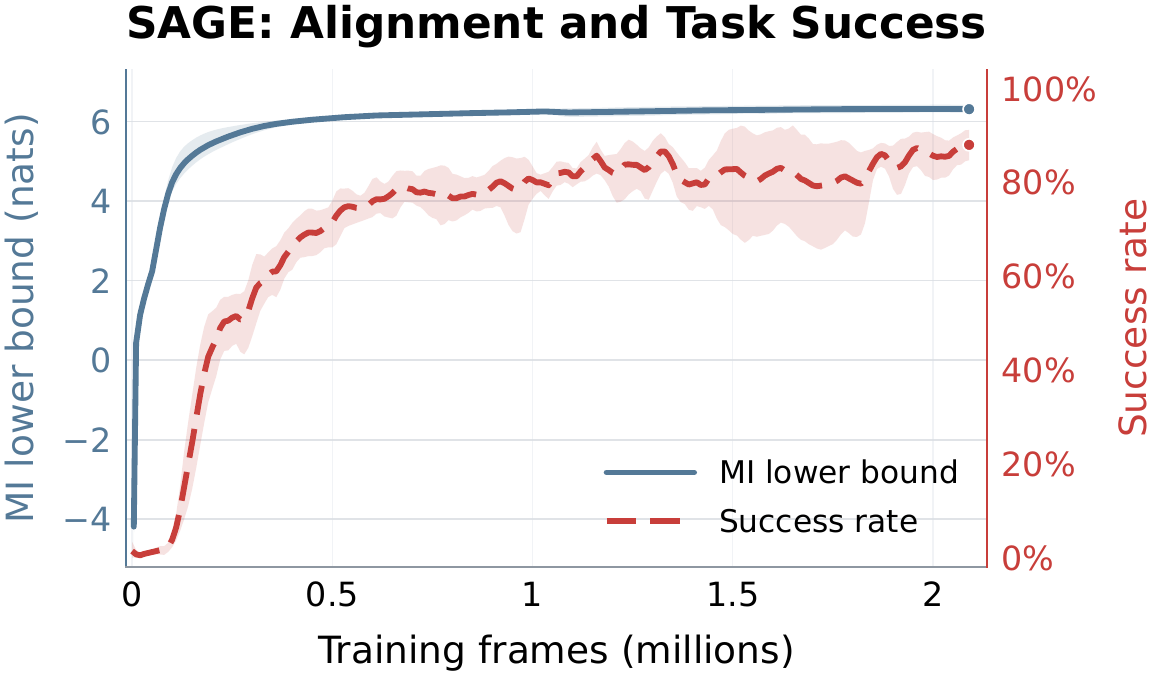}
	\caption{InfoNCE-based mutual information lower bound between visual and state representations (blue, left axis) and task success rate (red, right axis) for SAGE during training on three Adroit tasks. Both metrics use the same 11 runs: four seeds each for Door and Hammer and three for Pen. Curves show equally weighted task means after time-weighted smoothing over the preceding 50,000 frames for each run. Shading indicates 95\% bootstrap confidence intervals from seed resampling within each task.}
	\label{fig:mi_adroit}
\end{figure}

\section{Task-Level Comparison with State-Based SAC}
\label{app:state_based_task_results}
\begin{figure*}[pos=t]
    \centering
    \includegraphics[width=0.31\linewidth]{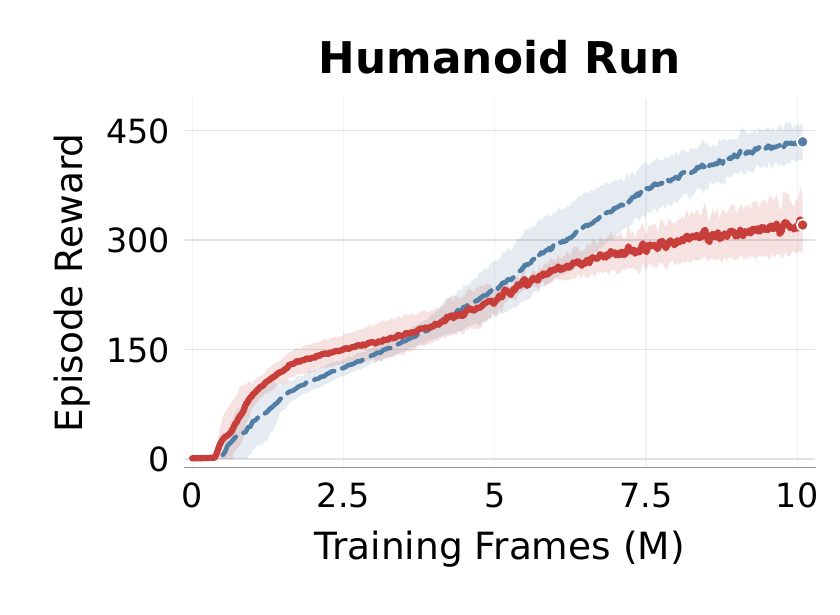}
    \hfill
    \includegraphics[width=0.31\linewidth]{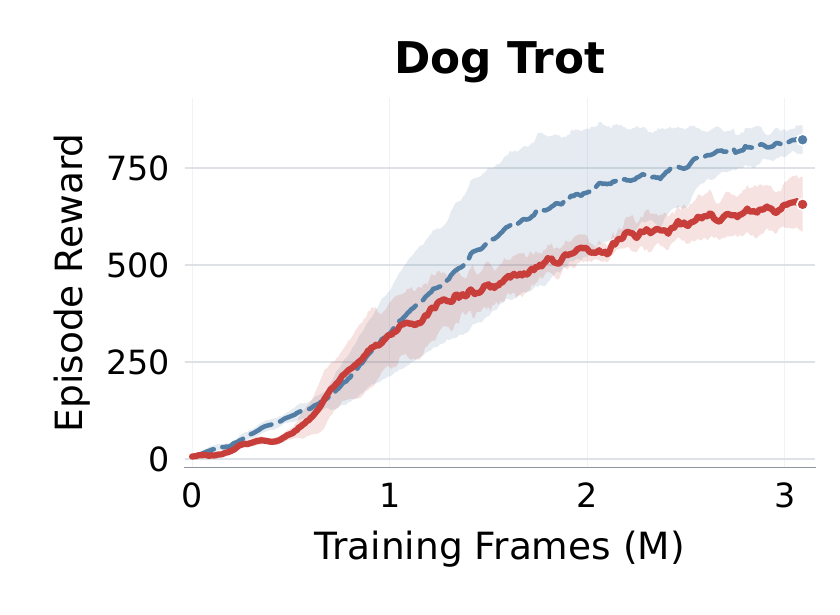}
    \hfill
    \includegraphics[width=0.31\linewidth]{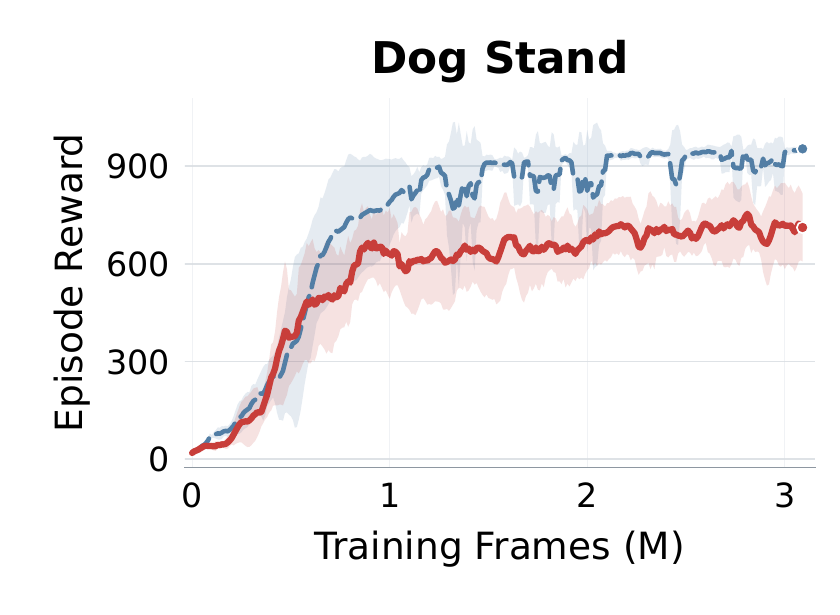}
    \par\vspace{0.5em}
    \includegraphics[width=0.31\linewidth]{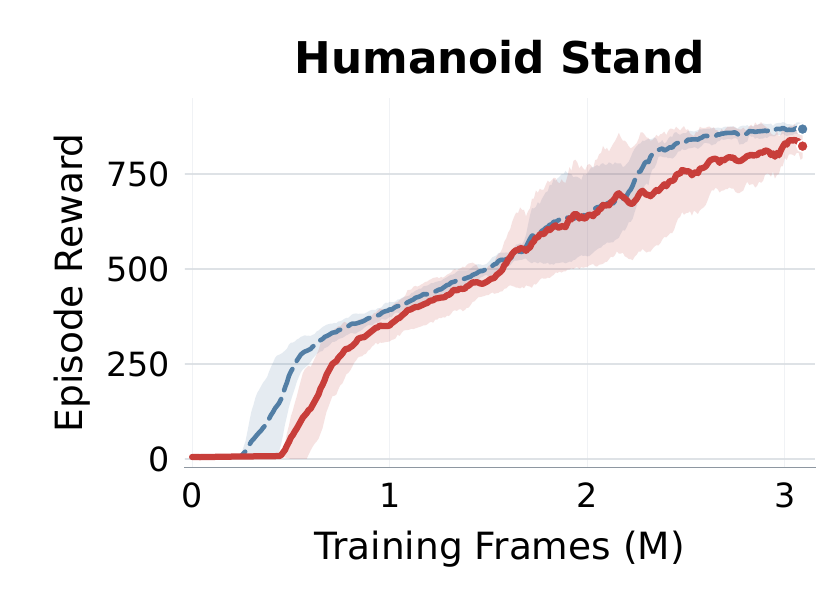}
    \hspace{0.03\linewidth}
    \includegraphics[width=0.31\linewidth]{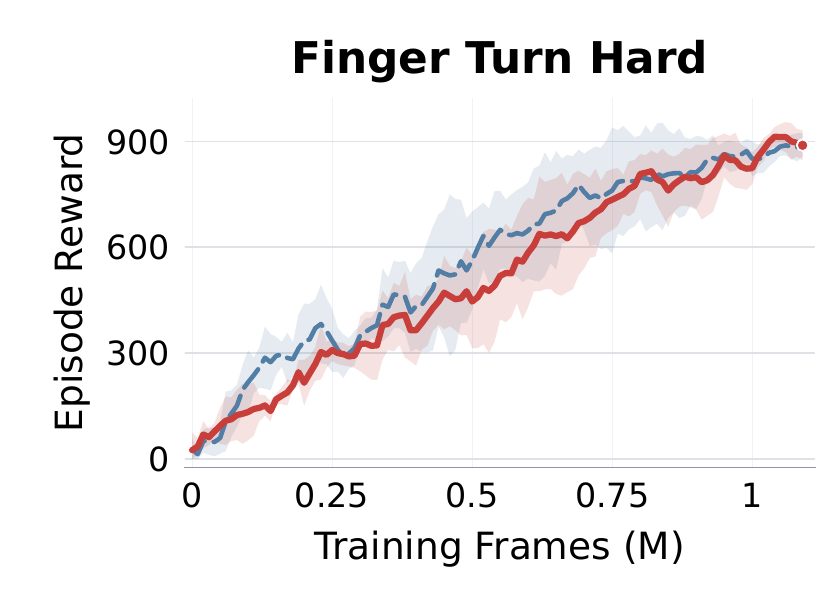}
	\par\vspace{0.1em}
    \includegraphics[width=0.28\linewidth]{Figures/Comparison_with_SAC/legend.pdf}

    \caption{Performance of SAGE against state-based SAC on five DeepMind Control Suite tasks. Results are averaged over four random seeds, and shaded regions indicate the standard deviation across seeds.}
    \label{fig:state_based_SAC_task_level}
\end{figure*}
Fig.~\ref{fig:state_based_SAC_task_level} presents the task-level learning curves of SAGE and state-based SAC on the five DeepMind Control Suite tasks. State-based SAC directly receives low-dimensional physical state observations, whereas SAGE is evaluated exclusively from image observations. On Fingerturnhard and Humanoidstand, SAGE achieves performance close to that of state-based SAC, with only a modest gap between the two methods. The gap becomes more pronounced on the more challenging Humanoidrun, Dogstand, and Dogtrot tasks, where SAGE underperforms its state-based counterpart. These results suggest that recovering task-relevant information from images becomes increasingly difficult as the control problem grows more complex, while state-based SAC benefits from direct access to compact and informative state observations.
\section{Computational Efficiency of SAGE}
\label{app:time_efficiency}
We compare the computational efficiency of SAGE with the considered RL baselines in Table~\ref{tab:time_efficiency}. Training throughput is measured in frames per second (FPS), where a higher value indicates greater computational efficiency. For a fair comparison, all methods are evaluated using NVIDIA GeForce RTX 3090 GPUs under the same hardware setting.

State-based SAC achieves the highest throughput because it operates directly on low-dimensional physical states, thereby avoiding the computational overhead of visual representation learning. Among the image-based methods, DrQ-v2 is relatively fast, partly due to its smaller batch size of 256. In contrast, SAGE and TACO exhibit lower throughput because both incorporate an auxiliary contrastive-learning objective based on the InfoNCE loss. This objective uses a larger batch size of 1024 to provide sufficient negative samples, resulting in increased computation and memory costs. TD-MPC2 achieves throughput comparable to SAGE and TACO despite using a smaller batch size of 256. This is mainly because TD-MPC2 performs online planning to select actions during environment interaction, introducing substantial computational overhead at each interaction step. Overall, the lower throughput of these methods arises from different sources: contrastive representation learning and larger-batch optimization in SAGE and TACO, and planning-based action selection in TD-MPC2.
\begin{table}[pos=t]
\centering
\caption{Training throughput of SAGE and the considered baselines.}
\label{tab:time_efficiency}
\begin{tabular}{@{}ccc@{}}
\toprule
\textbf{SAGE} (\textbf{B}:1024) &
\textbf{DrQv2} (\textbf{B}:256) &
\textbf{TD-MPC2} (\textbf{B}:256) \\
\midrule
17 & 47 & 18 \\
\midrule
\textbf{SAC} (\textbf{B}:256) &
\textbf{CURL} (\textbf{B}:512) &
\textbf{TACO} (\textbf{B}:1024) \\
\midrule
54 & 31 & 18 \\
\bottomrule
\end{tabular}
\par\smallskip
\begin{minipage}{\linewidth}\footnotesize
\textit{Note.} Values are frames per second (FPS); B denotes batch size.
All methods use NVIDIA GeForce RTX 3090 GPUs. SAC uses state observations.
\end{minipage}
\end{table}
\section{GPU Memory Usage}
\label{app:gpu_memory}
We further compare the GPU memory usage of SAGE with that of the considered baselines. As reported in Table~\ref{tab:gpu_memory}, SAGE and TACO require more GPU memory than the other methods. Their larger memory footprints are primarily attributable to the batch size of 1024 used for contrastive representation learning, which increases the memory required to store samples and intermediate activations. SAGE consumes more GPU memory than TACO because it maintains two actor-critic modules within its learning framework. In contrast, state-based SAC has the smallest memory footprint, as it operates on low-dimensional physical states and does not require an image encoder.
\begin{table}[pos=H]
    \centering
    \caption{GPU memory usage of SAGE and the considered baselines under their
    respective training configurations. All measurements are obtained on NVIDIA
    GeForce RTX 3090 GPUs.}
    \label{tab:gpu_memory}
    \setlength{\tabcolsep}{8pt}
    \begin{tabular}{lc}
        \toprule
        Method & GPU Memory (MiB) \\
        \midrule
        State-based SAC & 1,532 \\
        TD-MPC2         & 2,326 \\
        DrQ-v2          & 2,714 \\
        CURL            & 4,180 \\
        TACO            & 6,902 \\
        SAGE            & 7,634 \\
        \bottomrule
    \end{tabular}
\end{table}

Despite their different memory footprints, SAGE, TACO, and TD-MPC2 achieve comparable training throughput. This observation highlights that GPU memory usage and training speed are governed by different factors. Memory usage is strongly affected by batch size, model architecture, and stored activations, whereas training throughput also depends on the computational complexity of network updates, environment interaction, and action selection.
\section{PyTorch-like Implementation}
\label{Code_details}
Listings~\ref{lst:sage_behavior}--\ref{lst:sage_auxiliary} summarize the implementation. Each branch $b\in\{s,o\}$ has an encoder \texttt{E\_b}, action encoder \texttt{A\_b}, actor \texttt{pi\_b}, twin critic \texttt{Q\_b}, and auxiliary heads \texttt{P\_b} (projection), \texttt{R\_b} (reward), and \texttt{T\_b} (dynamics). Critic and auxiliary learning share \texttt{E\_b} and \texttt{A\_b}. Initialization and bookkeeping are omitted; \texttt{aug} denotes random shifts with padding 4.

\paragraph{Behavior selection.}
The pseudocode uses the main-text convention: \texttt{alpha} ($\alpha_k$) is the student-selection probability, and \texttt{beta} ($\beta_k$) is the student's TD-loss weight. Both increase as the complements of the decreasing teacher schedules, as written explicitly below. Policies use truncated-normal exploration with clipped noise; evaluation returns the visual actor's mean.

\noindent\begin{minipage}{\linewidth}
\begin{lstlisting}[language=Python, caption={Scheduled behavior selection and visual deployment.}, label={lst:sage_behavior}]
@torch.no_grad()
def act(o, s, step, evaluate=False):
    std = std_schedule(step)
    if evaluate:
        return pi_o(E_o(o), std).mean
    if step < exploration_steps:
        return uniform_action(-1, 1)

    alpha = 1 - schedule(teacher_act_schedule, step)
    if rand() < alpha:
        dist = pi_o(E_o(o), std)
    else:
        dist = pi_s(E_s(s), std)
    return dist.sample(clip=noise_clip)
\end{lstlisting}
\end{minipage}

\paragraph{Training update.}
\texttt{unpack} returns time-major replay sequences with horizon $n$ ($n=3$ in experiments); for compactness, the listing displays nonterminal segments. \texttt{qmin} takes the twin-Q minimum using \texttt{A(a)}, and \texttt{twin\_mse} sums the two MSE losses. \texttt{optimize} zeros, backpropagates, and steps the named optimizers; \texttt{enc\_b\_opt} contains \texttt{E\_b} and \texttt{A\_b}. Targets \texttt{Qs\_t}, \texttt{Qo\_t}, and \texttt{pis\_t} start as online copies and use online encoders. \texttt{ema} applies $\theta^-\leftarrow(1-\rho)\theta^-+\rho\theta$.

\begin{lstlisting}[language=Python, caption={Critic updates, actor updates, and target averaging.}, label={lst:sage_update}]
def update(batch, step):
    if step % update_every != 0:
        return
    o, s, a, r = unpack(batch)
    std = std_schedule(step)
    beta = 1 - schedule(teach_alpha_schedule, step)
    Rn = sum(gamma**i * r[i] for i in range(n))
    hs = E_s(s[0])
    ho = E_o(aug(o[0]))

    # Detached n-step TD and teacher-value targets.
    with torch.no_grad():
        hs_n = E_s(s[n])
        ho_n = E_o(aug(o[n]))
        as_n = pi_s(hs_n, std).sample(clip=noise_clip)
        ao_n = pi_o(ho_n, std).sample(clip=noise_clip)
        ys = Rn + gamma**n * qmin(
            Qs_t, hs_n, as_n, A_s)
        yo = Rn + gamma**n * qmin(
            Qo_t, ho_n, ao_n, A_o)
        qt = qmin(Qs_t, hs, a[0], A_s)

    # Critic gradients also reach E_b and A_b.
    Ls = twin_mse(Q_s(hs, a[0], A_s), ys)
    optimize(Ls, q_s_opt, enc_s_opt)
    qo = Q_o(ho, a[0], A_o)
    Lo = (beta * twin_mse(qo, yo)
          + (1 - beta) * twin_mse(qo, qt))
    optimize(Lo, q_o_opt, enc_o_opt)

    # Teacher RL; student distillation from EMA actor.
    hs, ho = hs.detach(), ho.detach()
    action = pi_s(hs, std).sample(clip=noise_clip)
    Lpi_s = -qmin(Q_s, hs, action, A_s).mean()
    optimize(Lpi_s, pi_s_opt)
    with torch.no_grad():
        teacher_mean = pis_t(hs, std).mean
    Lpi_o = mse(pi_o(ho, std).mean, teacher_mean)
    optimize(Lpi_o, pi_o_opt)

    # Target averaging precedes auxiliary learning.
    ema(Qs_t, Q_s, rho)
    ema(Qo_t, Q_o, rho)
    ema(pis_t, pi_s, rho)

    # Auxiliary learning uses the first one-step pair.
    update_auxiliary(o[0], s[0], a[0], r[0],
                     o[1], s[1])
\end{lstlisting}

\paragraph{Asymmetric representation learning.}
Auxiliary learning recomputes features from the first one-step transition. \texttt{T\_b} predicts a diagonal Gaussian with standard deviations in $[10^{-4},10]$; dynamics use Gaussian NLL. Auxiliary optimizers include the shared encoders, projection and prediction heads, plus \texttt{W} for vision. Flags select auxiliary objectives and the second augmented view; \texttt{cat} concatenates features.

\begin{lstlisting}[language=Python, caption={One-step auxiliary prediction and state--vision alignment.}, label={lst:sage_auxiliary}]
def gaussian_nll(prediction, target):
    mu, std = prediction
    error = (mu - target.detach()) / std
    return (0.5 * error.square() + std.log()).mean()

def align(zo, zs):
    logits = zo @ W @ zs.detach().T
    labels = arange(zo.shape[0], device=zo.device)
    return cross_entropy(logits, labels)

def update_auxiliary(o, s, a, r, on, sn):
    # State prediction learns the physical reference.
    zs = P_s(E_s(s))
    us = A_s(a)
    with torch.no_grad():
        zs_next = P_s(E_s(sn))
    Ls = (mse(R_s(cat(zs, us)), r)
          + gaussian_nll(T_s(zs, us), zs_next))
    optimize(Ls, aux_s_opt)

    # Retain pre-step state keys; align() detaches them.
    zo = P_o(E_o(aug(o)))
    uo = A_o(a)
    Lo = 0
    if use_nce:
        Lo += align(zo, zs)
    if use_second_view:
        zo_view = P_o(E_o(aug(o)))
        Lo += align(zo_view, zs)
    if use_reward:
        Lo += mse(R_o(cat(zo, uo)), r)
    if use_dynamics:
        with torch.no_grad():
            zo_next = P_o(E_o(aug(on)))
        Lo += gaussian_nll(T_o(zo, uo), zo_next)
    optimize(Lo, aux_o_opt)
\end{lstlisting}
\ifSubfilesClassLoaded{%
  \bibliographystyle{elsarticle-num-names}
  \bibliography{references}

@article{lambrechts2024informed,
  title={Informed {POMDP}: Leveraging Additional Information in Model-Based {RL}},
  author={Lambrechts, Gaspard and Bolland, Adrien and Ernst, Damien},
  journal={Reinforcement Learning Journal},
  volume={2},
  pages={763--784},
  year={2024},
  url={https://rlj.cs.umass.edu/2024/papers/Paper105.html}
}

@inproceedings{hu2024privileged,
  title={Privileged Sensing Scaffolds Reinforcement Learning},
  author={Hu, Edward S and Springer, James and Rybkin, Oleh and Jayaraman, Dinesh},
  booktitle={The Twelfth International Conference on Learning Representations},
  year={2024},
  url={https://openreview.net/forum?id=EpVe8jAjdx}
}

@inproceedings{
	huang2025pigdreamer,
	title={{PIGD}reamer: Privileged Information Guided World Models for Safe Partially Observable Reinforcement Learning},
	author={Huang, Dongchi and Wang, Jiaqi and Li, Yang and Xia, Chunhe and Zhang, Tianle and Zhang, Kaige},
	booktitle={Proceedings of the 42nd International Conference on Machine Learning},
	volume={267},
	pages={25859--25875},
	publisher={PMLR},
	year={2025},
	url={https://proceedings.mlr.press/v267/huang25ai.html}
}

@inproceedings{ross2011reduction,
  title={A Reduction of Imitation Learning and Structured Prediction to No-Regret Online Learning},
  author={Ross, Stephane and Gordon, Geoffrey and Bagnell, Drew},
  booktitle={Proceedings of the Fourteenth International Conference on Artificial Intelligence and Statistics},
  volume={15},
  pages={627--635},
  year={2011},
  publisher={PMLR},
  url={https://proceedings.mlr.press/v15/ross11a.html}
}

@inproceedings{schwab2019simultaneously,
  title={Simultaneously Learning Vision and Feature-Based Control Policies for Real-World Ball-In-A-Cup},
  author={Schwab, Devin and Springenberg, Jost Tobias and Martins, Murilo Fernandes and Neunert, Michael and Lampe, Thomas and Abdolmaleki, Abbas and Hertweck, Tim and Hafner, Roland and Nori, Francesco and Riedmiller, Martin},
  booktitle={Proceedings of Robotics: Science and Systems XV},
  year={2019},
  doi={10.15607/RSS.2019.XV.027},
  url={https://www.roboticsproceedings.org/rss15/p27.html}
}

@inproceedings{salter2021attention,
  title={Attention-Privileged Reinforcement Learning},
  author={Salter, Sasha and Rao, Dushyant and Wulfmeier, Markus and Hadsell, Raia and Posner, Ingmar},
  booktitle={Proceedings of the 2020 Conference on Robot Learning},
  series={Proceedings of Machine Learning Research},
  volume={155},
  pages={394--408},
  publisher={PMLR},
  year={2021},
  url={https://proceedings.mlr.press/v155/salter21a.html}
}

@article{haarnoja2018soft,
  title={Soft actor-critic algorithms and applications},
  author={Haarnoja, Tuomas and Zhou, Aurick and Hartikainen, Kristian and Tucker, George and Ha, Sehoon and Tan, Jie and Kumar, Vikash and Zhu, Henry and Gupta, Abhishek and Abbeel, Pieter and Levine, Sergey},
  journal={arXiv},
  year={2018},
  doi={10.48550/arXiv.1812.05905},
  url={https://arxiv.org/abs/1812.05905}
}

@inproceedings{rusu2015policy,
  title={Policy distillation},
  author={Rusu, Andrei A and Gómez Colmenarejo, Sergio and Gulcehre, Caglar and Desjardins, Guillaume and Kirkpatrick, James and Pascanu, Razvan and Mnih, Volodymyr and Kavukcuoglu, Koray and Hadsell, Raia},

  year={2016},
  booktitle={International Conference on Learning Representations},
  url={https://arxiv.org/abs/1511.06295}
}

@inproceedings{
dunion2024multiview,
title={Multi-view Disentanglement for Reinforcement Learning with Multiple Cameras},
author={Mhairi Dunion and Stefano V Albrecht},
booktitle={Reinforcement Learning Conference},
year={2024},
url={https://openreview.net/forum?id=BvASAzGejM}
}

@inproceedings{gelada2019deepmdp,
  title={{DeepMDP}: Learning Continuous Latent Space Models for Representation Learning},
  author={Gelada, Carles and Kumar, Saurabh and Buckman, Jacob and Nachum, Ofir and Bellemare, Marc G},
  booktitle={Proceedings of the 36th International Conference on Machine Learning},
  pages={2170--2179},
  year={2019},
  volume={97},
  publisher={PMLR},
  url={https://proceedings.mlr.press/v97/gelada19a.html}
}

@inproceedings{yarats2021improving,
  title={Improving sample efficiency in model-free reinforcement learning from images},
  author={Yarats, Denis and Zhang, Amy and Kostrikov, Ilya and Amos, Brandon and Pineau, Joelle and Fergus, Rob},
  booktitle={Proceedings of the AAAI Conference on Artificial Intelligence},
  volume={35},
  number={12},
  pages={10674--10681},
  year={2021},
  doi={10.1609/aaai.v35i12.17276}
}

@inproceedings{messikommer2025student,
  title={Student-informed teacher training},
  author={Messikommer, Nico and Xing, Jiaxu and Aljalbout, Elie and Scaramuzza, Davide},
  booktitle={International Conference on Learning Representations},


  year={2025},
  url={https://openreview.net/forum?id=iBqKEehlUp}
}

@inproceedings{chen2020learning,
  title={Learning by cheating},
  author={Chen, Dian and Zhou, Brady and Koltun, Vladlen and Kr{\"a}henb{\"u}hl, Philipp},
  booktitle={Proceedings of the Conference on Robot Learning},
  pages={66--75},
  year={2020},
  volume={100},
  publisher={PMLR},
  url={https://proceedings.mlr.press/v100/chen20a.html}
}

@inproceedings{wang2025learning,
  title={Learning Fused State Representations for Control from Multi-View Observations},
  author={Wang, Zeyu and Li, Yao-Hui and Li, Xin and Zang, Hongyu and Laroche, Romain and Islam, Riashat},
  booktitle={Proceedings of the 42nd International Conference on Machine Learning},
  pages={63365--63386},
  year={2025},
  volume={267},
  publisher={PMLR},
  url={https://proceedings.mlr.press/v267/wang25ay.html}
}

@inproceedings{hansen2021stabilizing,
  title={Stabilizing Deep {Q}-Learning with {ConvNets} and Vision Transformers under Data Augmentation},
  author={Hansen, Nicklas and Su, Hao and Wang, Xiaolong},
  booktitle={Advances in Neural Information Processing Systems},
  volume={34},
  pages={3680--3693},
  year={2021},
  url={https://proceedings.neurips.cc/paper/2021/hash/1e0f65eb20acbfb27ee05ddc000b50ec-Abstract.html}
}

@article{oord2018representation,
  title={Representation learning with contrastive predictive coding},
  author={van den Oord, Aaron and Li, Yazhe and Vinyals, Oriol},
  journal={arXiv},
  year={2018},
  doi={10.48550/arXiv.1807.03748},
  url={https://arxiv.org/abs/1807.03748}
}

@inproceedings{schwarzer2021data,
  title={Data-Efficient Reinforcement Learning with Self-Predictive Representations},
  author={Schwarzer, Max and Anand, Ankesh and Goel, Rishab and Hjelm, R Devon and Courville, Aaron and Bachman, Philip},
  year={2021},
  booktitle={International Conference on Learning Representations},
  url={https://openreview.net/forum?id=uCQfPZwRaUu}
}

@inproceedings{
yarats2022mastering,
title={Mastering Visual Continuous Control: Improved Data-Augmented Reinforcement Learning},
author={Denis Yarats and Rob Fergus and Alessandro Lazaric and Lerrel Pinto},
booktitle={International Conference on Learning Representations},
year={2022},
url={https://openreview.net/forum?id=_SJ-_yyes8}
}

@inproceedings{yarats2020image,
  title={Image Augmentation Is All You Need: Regularizing Deep Reinforcement Learning from Pixels},
  author={Yarats, Denis and Kostrikov, Ilya and Fergus, Rob},
  booktitle={International Conference on Learning Representations},
  year={2021},
  url={https://openreview.net/forum?id=GY6-6sTvGaf}
}

@inproceedings{laskin2020reinforcement,
  sortname={Laskin, M. and Lee, Kimin and Stooke, Adam and Pinto, Lerrel and Abbeel, Pieter and Srinivas, Aravind},
  title={Reinforcement Learning with Augmented Data},
  author={Laskin, Misha and Lee, Kimin and Stooke, Adam and Pinto, Lerrel and Abbeel, Pieter and Srinivas, Aravind},
  booktitle={Advances in Neural Information Processing Systems},
  volume={33},
  pages={19884--19895},
  year={2020},
  url={https://proceedings.neurips.cc/paper_files/paper/2020/hash/e615c82aba461681ade82da2da38004a-Abstract.html}
}

@inproceedings{kumar2021rma,
  title={{RMA}: Rapid Motor Adaptation for Legged Robots},
  author={Kumar, Ashish and Fu, Zipeng and Pathak, Deepak and Malik, Jitendra},

  year={2021},
  publisher={Robotics: Science and Systems Foundation},
  booktitle={Proceedings of Robotics: Science and Systems XVII},
  doi={10.15607/RSS.2021.XVII.011},
  url={https://www.roboticsproceedings.org/rss17/p011.html}
}

@inproceedings{pinto2018asymmetric,
  title={Asymmetric Actor Critic for Image-Based Robot Learning},
  author={Pinto, Lerrel and Andrychowicz, Marcin and Welinder, Peter and Zaremba, Wojciech and Abbeel, Pieter},

  year={2018},
  publisher={Robotics: Science and Systems Foundation},
  booktitle={Proceedings of Robotics: Science and Systems XIV},
  doi={10.15607/RSS.2018.XIV.008},
  url={https://www.roboticsproceedings.org/rss14/p08.html}
}

@inproceedings{rajeswaran2018learning,
  title={Learning Complex Dexterous Manipulation with Deep Reinforcement Learning and Demonstrations},
  author={Rajeswaran, Aravind and Kumar, Vikash and Gupta, Abhishek and Vezzani, Giulia and Schulman, John and Todorov, Emanuel and Levine, Sergey},

  year={2018},
  publisher={Robotics: Science and Systems Foundation},
  booktitle={Proceedings of Robotics: Science and Systems XIV},
  doi={10.15607/RSS.2018.XIV.049},
  url={https://www.roboticsproceedings.org/rss14/p49.html}
}

@inproceedings{
hansen2024tdmpc,
title={{TD}-{MPC}2: Scalable, Robust World Models for Continuous Control},
author={Nicklas Hansen and Hao Su and Xiaolong Wang},
booktitle={The Twelfth International Conference on Learning Representations},
year={2024},
url={https://openreview.net/forum?id=Oxh5CstDJU}
}

@inproceedings{
zhang2021learning,
title={Learning Invariant Representations for Reinforcement Learning without Reconstruction},
author={Amy Zhang and Rowan Thomas McAllister and Roberto Calandra and Yarin Gal and Sergey Levine},
booktitle={International Conference on Learning Representations},
year={2021},
url={https://openreview.net/forum?id=-2FCwDKRREu}
}

@inproceedings{zang2022simsr,
  title={{SimSR}: Simple Distance-Based State Representations for Deep Reinforcement Learning},
  author={Zang, Hongyu and Li, Xin and Wang, Mingzhong},
  booktitle={Proceedings of the AAAI Conference on Artificial Intelligence},
  volume={36},
  number={8},
  pages={8997--9005},
  year={2022},
  doi={10.1609/aaai.v36i8.20883}
}

@inproceedings{yu2020meta,
  title={{Meta-World}: A Benchmark and Evaluation for Multi-Task and Meta Reinforcement Learning},
  author={Yu, Tianhe and Quillen, Deirdre and He, Zhanpeng and Julian, Ryan and Hausman, Karol and Finn, Chelsea and Levine, Sergey},
  booktitle={Proceedings of the Conference on Robot Learning},
  pages={1094--1100},
  year={2020},
  volume={100},
  publisher={PMLR},
  url={https://proceedings.mlr.press/v100/yu20a.html}
}

@article{tassa2018deepmind,
  title={{DeepMind} Control Suite},
  author={Tassa, Yuval and Doron, Yotam and Muldal, Alistair and Erez, Tom and Li, Yazhe and de Las Casas, Diego and Budden, David and Abdolmaleki, Abbas and Merel, Josh and Lefrancq, Andrew and Lillicrap, Timothy and Riedmiller, Martin},
  journal={arXiv},
  year={2018},
  doi={10.48550/arXiv.1801.00690},
  url={https://arxiv.org/abs/1801.00690}
}

@article{hafner2025mastering,
  title={Mastering diverse control tasks through world models},
  author={Hafner, Danijar and Pasukonis, Jurgis and Ba, Jimmy and Lillicrap, Timothy},
  journal={Nature},
  volume={640},
  number={8059},
  pages={647--653},
  year={2025},
  publisher={Nature},
  doi={10.1038/s41586-025-08744-2}
}

@inproceedings{NEURIPS2023_96d00450,
 author = {Zheng, Ruijie and Wang, Xiyao and Sun, Yanchao and Ma, Shuang and Zhao, Jieyu and Xu, Huazhe and Daum\'{e}, III, Hal and Huang, Furong},
 booktitle = {Advances in Neural Information Processing Systems},
 editor = {A. Oh and T. Naumann and A. Globerson and K. Saenko and M. Hardt and S. Levine},
 pages = {48203--48225},
 publisher = {Curran Associates, Inc.},
 title = {{TACO}: Temporal Latent Action-Driven Contrastive Loss for Visual Reinforcement Learning},
 url = {https://proceedings.neurips.cc/paper_files/paper/2023/file/96d00450ed65531ffe2996daed487536-Paper-Conference.pdf},
 volume = {36},
 year = {2023}
}

@inproceedings{laskin2020curl,
  sortname={Laskin, M. and Srinivas, Aravind and Abbeel, Pieter},
  title={{CURL}: Contrastive Unsupervised Representations for Reinforcement Learning},
  author={Laskin, Michael and Srinivas, Aravind and Abbeel, Pieter},
  booktitle={Proceedings of the 37th International Conference on Machine Learning},
  year={2020},
  volume={119},
  pages={5639--5650},
  publisher={PMLR},
  url={https://proceedings.mlr.press/v119/laskin20a.html}
}

@article{wang2024cts,
  title={{CTS}: Concurrent Teacher-Student Reinforcement Learning for Legged Locomotion},
  author={Wang, Hongxi and Luo, Haoxiang and Zhang, Wei and Chen, Hua},
  journal={IEEE Robot. Autom. Lett.},
  volume={9},
  number={11},
  pages={9191--9198},
  year={2024},
  doi={10.1109/LRA.2024.3457379},
  publisher={IEEE}
}
}{}
\end{document}

\end{document}